\documentclass[10pt,twocolumn,letterpaper]{article}

\usepackage[pagenumbers]{cvpr}%

\usepackage{cuted}%

\usepackage{currfile}%

\usepackage{caption}%

\usepackage{amsfonts}
\usepackage{algorithm}
\usepackage{algpseudocode}
\usepackage{pifont}
\usepackage{multirow}
\usepackage{makecell}

\definecolor{cvprblue}{rgb}{0.21,0.49,0.74}

\title{Generative Modeling via
Nonparametric Kernel Score Matching}

\makeatletter
\g@addto@macro\@title{\thanks{\raggedright Code is available at \href{https://github.com/dehyuan/Generative-Modeling-via-NKSME}{\mbox{\nolinkurl{github.com/dehyuan/Generative-Modeling-via-NKSME}}}}}
\makeatother
\usepackage[pagebackref,breaklinks,colorlinks,allcolors=cvprblue]{hyperref}
\usepackage{refcount}%

\author{Deheng Yuan\\
Department of Mathematical Sciences\\
Tsinghua University\\
School of Physical and Mathematical Sciences\\
Nanyang Technological University\\
{\tt\small ydh22@mails.tsinghua.edu.cn}
\and
Zhongjian Wang\\
School of Physical and Mathematical Sciences\\
Nanyang Technological University\\
{\tt\small zhongjian.wang@ntu.edu.sg}
\and
Zhongyi Huang\\
Department of Mathematical Sciences\\
Tsinghua University\\
{\tt\small zhongyih@tsinghua.edu.cn}
}

\begin{document}
\maketitle

\begin{abstract}
One-step generative models map noise to data with a single network evaluation, avoiding the iterative sampling of multi-step models such as diffusion models.
In this paper, we present a novel one-step generative model based on the nonparametric kernel score matching estimator (NKSME).
The generator is trained from scratch by directly minimizing the Kullback--Leibler (KL) divergence between the generated and target distributions, where the gradient of this objective with respect to each generated sample is the difference between their scores.
To estimate the gradient, we exploit NKSME, a closed-form score estimator obtained by regularized score matching in a reproducing kernel Hilbert space.
Each training step thus reduces to two score estimates on a mini-batch, without auxiliary networks.
Our NKSME-based model descends the unsmoothed KL divergence, unlike the recent drifting model and its variants, which rely on kernel-smoothed score estimates.
Moreover, NKSME approximates the scores in a flexible small space, spanned by kernels centered at a few random samples, which reduces the computational cost to nearly linear in the number of samples.
Our NKSME-based generative model performs comparably to drifting models on CIFAR-10 image generation, and is more flexible and scalable.
\end{abstract}

\section{Introduction}
\label{sec:intro}

Generative modeling can be formulated as learning a map $f_\theta$ whose push-forward of a simple noise distribution matches the data distribution.
Diffusion models~\cite{sohl2015deep,song2019generative,ho2020denoising,song2021score} and flow matching~\cite{lipman2023flow,liu2023flow,albergo2023building} learn such maps implicitly as the solutions of differential equations, and achieve excellent sample quality.
Their sampling, however, requires many network evaluations.
The number of evaluations was reduced by later works~\cite{song2021denoising,karras2022elucidating}.
This further motivated many works on one-step generators, which produce a sample with only a single network evaluation.
Without iterative refinement, the difficulty shifts from sampling to training, so the design of the training method becomes central.
Some works distill a pre-trained multi-step teacher~\cite{salimans2022progressive,song2023consistency,lu2025simplifying,luo2023diff,yin2024one,zhou2024score}, while others train from scratch with adversarial~\cite{goodfellow2014generative,karras2019style}, moment-matching~\cite{li2015generative,dziugaite2015training} or average-velocity~\cite{geng2025mean} objectives.

A recent and successful approach is the drifting model~\cite{deng2026generative}, which moves generated samples along a kernel-based drifting field that attracts them toward the data and repels them from one another, and achieved a state-of-the-art one-step FID on ImageNet $256\times256$ at the time of its release; more recent one-step methods have since reported lower FIDs~\cite{han2026one,park2026are}.
Several subsequent analyses have shown that, with a Gaussian kernel, the drifting field is exactly the difference between the scores of the kernel-smoothed data and generated distributions~\cite{lai2026unified,turan2026generative,cao2026gradient,estebancasadevall2026kernel}.
In other words, drifting estimates each score with a kernel density plug-in estimator and descends a KL divergence between smoothed distributions, rather than between the distributions themselves.
Smoothing attenuates differences below the kernel bandwidth, which slows the recovery of fine-scale structure~\cite{brown2026second,stephanovitch2026convergence} and blurs sharp features of the target distribution.

In this paper, we return to the unsmoothed objective and train a one-step generator by directly minimizing the KL divergence between the generated distribution $q$ and the target distribution $p$.
The gradient of this objective with respect to each generated sample is the score difference $\nabla \log q - \nabla \log p$, so that, at every training step, the problem reduces to estimating two score functions from mini-batches of generated and target samples.
Because the generated distribution changes after every update, the two scores must be re-estimated at every training step, which calls for a score estimator that is fast to compute.
This rules out neural score estimators, which require an auxiliary network to be trained~\cite{vincent2011connection,song2020sliced,luo2023diff,yin2024one}.
Kernel density plug-in estimators, in contrast, are easy to compute but reintroduce the smoothing discussed above.

We instead derive the nonparametric kernel score matching estimator (NKSME), a nonparametric kernel score estimator that minimizes a regularized score matching objective~\cite{hyvarinen2005estimation} over a reproducing kernel Hilbert space (RKHS) spanned by kernels centered at a random subset of the generated and data samples.
Such estimators, \eg, the Stein gradient estimators~\cite{li2018gradient,shi2018spectral,zhou2020nonparametric}, have mainly been used to estimate the score of a single distribution at its own samples.
In contrast, we estimate the scores of both the generated and the target distributions, and extrapolate the score of the target distribution at the generated samples.
NKSME admits a closed-form solution, requires no additional network, and is defined on the whole space, which makes this extrapolation possible.

Moreover, NKSME estimates the score $\nabla \log r$ of each distribution $r \in \{p, q\}$ itself, rather than the score of a kernel-smoothed version $r * k_\tau$ as kernel density plug-in estimators do.
The kernel only determines the RKHS in which the score is sought, and is never convolved with the distribution, so the KL objective is left unchanged.
NKSME is also computationally efficient.
Rather than placing one kernel at every sample, it approximates the scores in a flexible small space, spanned by kernels centered at a few random samples, whose number can be chosen independently of the number of samples.
Its cost thus grows nearly linearly with the number of samples, whereas that of the drifting field grows quadratically, which allows large mini-batches at a moderate cost.
As in drifting models, the framework extends naturally to the feature space of a pre-trained self-supervised encoder~\cite{he2020momentum,chen2020simple}, which is used only during training and adds no cost at inference.

The resulting NKSME-based generative model copes with two-dimensional toy distributions, placing almost no samples outside their support.
For image generation, we train pixel-space generators on CIFAR-10 for both unconditional and class-conditional generation, and compare our model with drifting models that share the same generators and pipeline.
On CIFAR-10 image generation, it performs comparably to drifting models, and is more flexible and scalable.

\section{KL-Based Generator Training with Kernel Score Estimation}
\label{sec:method}

We derive the KL-based loss and its gradient in Section~\ref{subsec:kl_loss}, NKSME in Section~\ref{subsec:kernel_score_matching}, the training procedure in Section~\ref{subsec:training}, its relation to other score estimators in Section~\ref{subsec:relation}, and its implementation in image generation in Section~\ref{subsec:conditional}.

\subsection{KL-Based Loss Function and Its Gradient}
\label{subsec:kl_loss}

\paragraph{Loss Function Defined by Kullback--Leibler Divergence.}
Let $p$ and $q$ be the target and generated distributions. 
We want to directly minimize the Kullback--Leibler (KL) divergence 
\begin{equation*}
    \mathrm{KL}(q \,\|\, p) = \int \log \frac{q(x)}{p(x)} \, dq(x)
\end{equation*}
with respect to $q$. 
Since $\mathrm{KL}(q \,\|\, p) \geq 0$ with equality if and only if $q = p$, minimizing it drives $q$ toward $p$.

More formally, assume that the distribution $q$ is generated by a neural network $f_{\theta}: \mathbb{R}^C \rightarrow \mathbb{R}^D$.
The input is $\epsilon \sim p_{\epsilon}$ (e.g., Gaussian white noise of dimension $C$), and the distribution $q$ of the output $x=f_{\theta}(\epsilon) \in \mathbb{R}^D$ is called the
push-forward distribution of $p_{\epsilon}$ under $f_{\theta}$ and denoted by
$q = q_{\theta} = (f_{\theta})_* p_{\epsilon}$, where $(f_{\theta})_*$ is called the push-forward induced by $f_{\theta}$.
The goal of generative modeling is to find $f_{\theta}$ such that $q_{\theta} \approx p$.

Letting $L_{\theta}(x) = \log \frac{q_{\theta}(x)}{p(x)}$, the loss function can be written as
\begin{equation}
\label{eq:loss_function}
    \mathcal{L}(\theta) \triangleq \mathbb{E}_{X \sim q_{\theta}}\left[L_{\theta}(X)\right] = \mathbb{E}_{\epsilon \sim p_{\epsilon}}\left[L_{\theta}(f_{\theta}(\epsilon))\right].
\end{equation}

\paragraph{Gradients of the Loss Function.}
To minimize the loss function $\mathcal{L}(\theta)$ by gradient descent
\begin{equation}
    \theta^{(t+1)} = \theta^{(t)} - \eta^{(t)} \cdot \frac{\partial \mathcal{L}}{\partial \theta}(\theta^{(t)}),
\end{equation}
or by any other gradient-based optimizer, it is necessary to effectively compute its gradient.
By~\eqref{eq:loss_function}, we have 
\begin{equation}
    \frac{\partial \mathcal{L}}{\partial \theta}(\theta) = \mathbb{E}_{\epsilon \sim p_{\epsilon}}\left[\frac{\partial L_{\theta}}{\partial x} (f_{\theta}(\epsilon)) \cdot \frac{\partial f_{\theta}}{\partial \theta} (\epsilon)\right],
\end{equation}
since the dependence of $L_{\theta}$ on $\theta$ through $q_{\theta}$ contributes $\mathbb{E}_{X \sim q_{\theta}}[\partial_{\theta} \log q_{\theta}(X)] = 0$.
This gradient is also used in one-step distillation~\cite{luo2023diff,yin2024one} and implicit models~\cite{li2018gradient,shi2018spectral}.
We can estimate the expectation term on the right-hand side by its sample mean
\begin{equation}
\label{eq:sample_mean}
    \frac{1}{N}\sum_{i = 1}^{N} \frac{\partial L_{\theta}}{\partial x} (x_i) \cdot \frac{\partial f_{\theta}}{\partial \theta} (\epsilon_i),
\end{equation}
where $\epsilon_i \sim p_{\epsilon}$ and $x_i = f_{\theta}(\epsilon_i)$, $i = 1, \dots, N$.

Since $\frac{\partial f_{\theta}}{\partial \theta}$ in~\eqref{eq:sample_mean} can be computed by backpropagation, it suffices to focus on the gradient
\begin{equation}
\label{eq:difference_of_score}
    \frac{\partial L_{\theta}}{\partial x}(x) = \nabla \log q_{\theta}(x) - \nabla \log p(x).
\end{equation}

The score difference~\eqref{eq:difference_of_score} is the negative velocity field of the Wasserstein gradient flow of $\mathrm{KL}(q \,\|\, p)$~\cite{jordan1998variational,ambrosio2008gradient}, and a gradient step on $\theta$ moves the generated samples along this flow only through the Jacobian of $f_\theta$.

\paragraph{Approximation of the Score Function as the Key Step.} 
For brevity, denote by $r$ a distribution that can be either $p$ or $q$.
The recurrent quantity in~\eqref{eq:difference_of_score} is
\begin{equation}
\label{eq:score_function}
    \nabla \log r(x),
\end{equation}
which is called the score function of $r$. 
Once the score function in~\eqref{eq:score_function} is effectively approximated for both $p$ and $q$, the gradient $\frac{\partial L_{\theta}}{\partial x}$ can be approximated as the difference between the two score functions. 
However, neither density is available in closed form.
The generated distribution $q$ is defined implicitly by the neural network $f_{\theta}$, and the target distribution $p$ is known only through data.
Moreover, since $q$ changes after every update of $\theta$, the approximation is repeated in each iteration and is therefore required to be efficient. 

For $r$ being either $p$ or $q$, only a batch of samples $z_i \sim r$, $i = 1, \dots, N$, is available, so that the problem reduces to a score matching problem, for which we develop efficient methods in Section~\ref{subsec:kernel_score_matching}.

\subsection{Nonparametric Kernel Score Matching}
\label{subsec:kernel_score_matching}
Consider the following score matching problem,
\begin{equation}
\label{eq:original_score_matching}
    \min_{\hat{s}}  \mathbb{E}_{X \sim r} \left[\|\nabla \log r(X)- \hat{s}(X) \|^2  \right],
\end{equation}
where $\hat{s}(x) = (\hat{s}^1(x), \dots, \hat{s}^D(x))^T$ is an approximation of $\nabla \log r(x)$ and each $\hat{s}^d(x)$ is assumed to be in an appropriate function space $\mathcal{H}$.
Under mild boundary conditions, integration by parts shows that~\eqref{eq:original_score_matching} is equivalent, up to an additive constant independent of $\hat{s}$, to the problem~\cite{hyvarinen2005estimation}
\begin{equation}
\label{eq:equivalent_score_matching}
    \min_{\hat{s}} \sum_{d = 1}^D \mathbb{E}_{X \sim r} \left[  (\hat{s}^d(X))^2 + 2\frac{\partial \hat{s}^d}{\partial x^d}(X) \right].
\end{equation}
We replace the expectation~\eqref{eq:equivalent_score_matching} with the sample mean on $z_k \sim r$, $k = 1, \dots, N$.
\begin{equation}
\label{eq:discrete_score_matching}
    \min_{\hat{s}} \frac{1}{N} \sum_{d = 1}^D \sum_{k = 1}^N   \left[(\hat{s}^d(z_k))^2 + 2\frac{\partial \hat{s}^d}{\partial x^d}(z_k)\right].
\end{equation}

Let $\mathcal{H}$ be the reproducing kernel Hilbert space (RKHS) spanned by $M$ basis functions $h_1, \dots, h_M$, whose choice is discussed in Section~\ref{subsec:training}, with the inner product $\langle h_i, h_j \rangle_{\mathcal{H}} = \delta_{ij}$. 
The number $M$ of basis functions need not equal the number $N$ of samples.
Provided that $h_1, \dots, h_M$ are linearly independent, this is the RKHS with the reproducing kernel $k_M(x, y) = \sum_{j=1}^M h_j(x)\, h_j(y)$.
Denote by $h = (h_1, \dots, h_M)$ the row vector of basis functions, and by $\mathcal{H}^D$ the space of vector fields $\hat{s} = (\hat{s}^1, \dots, \hat{s}^D)^T$ with $\hat{s}^d \in \mathcal{H}$, $d = 1, \dots, D$.
To avoid overfitting and numerical instability, we consider the regularized version of the problem given by
\begin{equation}
\label{eq:regularized_score_matching}
    \min_{\hat{s}} \frac{1}{N} \sum_{d = 1}^D \sum_{k = 1}^N  \left[(\hat{s}^d(z_k))^2 + 2\frac{\partial \hat{s}^d}{\partial x^d}(z_k)\right] + \lambda \sum_{d = 1}^D  \|\hat{s}^d\|_{\mathcal{H}}^2.
\end{equation}
Since $\hat{s}^d \in \mathcal{H}$, we can write 
\begin{equation}
\label{eq:parameterization}
    \hat{s} = h \Theta
\end{equation}
for $\Theta \in \mathbb{R}^{M \times D }$.
Since $\langle h_i, h_j \rangle_{\mathcal{H}} = \delta_{ij}$, the regularization term satisfies $\sum_{d=1}^D \|\hat{s}^d\|_{\mathcal{H}}^2 = \|\Theta\|_F^2$.
Let 
\begin{equation*}
    H = \begin{pmatrix}
        h_1(z_1)&\cdots &h_M(z_1)
        \\
        \vdots & \ddots & \vdots
        \\
        h_1(z_N)&\cdots &h_M(z_N)
    \end{pmatrix} \in \mathbb{R}^{N \times M},
\end{equation*}
and $K = \frac{1}{N} H^T H \in \mathbb{R}^{M \times M}$.
Further let $G \in \mathbb{R}^{D \times M}$ be given by
\begin{equation*}
    G = \frac{1}{N}\sum_{k = 1}^N
    \begin{pmatrix}
        \frac{\partial h_1}{\partial x^1}(z_k) & \cdots & \frac{\partial h_M}{\partial x^1}(z_k)
        \\
        \vdots & \ddots & \vdots
        \\
        \frac{\partial h_1}{\partial x^D}(z_k) & \cdots & \frac{\partial h_M}{\partial x^D}(z_k)
    \end{pmatrix}.
\end{equation*}
Substituting~\eqref{eq:parameterization} into~\eqref{eq:regularized_score_matching}, we can write~\eqref{eq:regularized_score_matching} as
\begin{equation}
\label{eq:matrix_score_matching}
    \min_{\Theta} \frac{1}{N}\|H\Theta\|_F^2+  2\mathrm{Tr} (G \Theta) + \lambda\|\Theta\|_F^2,
\end{equation}
where $\|\cdot\|_F$ denotes the Frobenius norm. 
Since $K$ is positive semi-definite and $\lambda > 0$, problem~\eqref{eq:matrix_score_matching} is strictly convex, and setting its gradient to zero gives the unique closed-form solution
\begin{equation}
\label{eq:solution}
\Theta^* = -(K+ \lambda I)^{-1}G^T.
\end{equation}
Then by~\eqref{eq:parameterization}, the approximation can be written as
\begin{equation}
    \hat{s} = h \Theta^* = -h(K+ \lambda I)^{-1}G^T. 
\end{equation}
It is called the nonparametric kernel score matching estimator (NKSME).
Computing NKSME thus amounts to forming $K$ and $G$ and solving one $M \times M$ linear system, whose cost is analyzed in the supplementary material.
Since NKSME is a finite linear combination of the basis functions, it is defined on all of $\mathbb{R}^D$.

\paragraph{Remark (Effect of the Regularization).}
Since $K$ is symmetric and positive semi-definite, it has an eigenvalue decomposition $K = \sum_{m=1}^M \sigma_m u_m u_m^T$ with eigenvalues $\sigma_1 \geq \dots \geq \sigma_M \geq 0$ and orthonormal eigenvectors $u_1, \dots, u_M \in \mathbb{R}^M$, so that~\eqref{eq:solution} becomes
\begin{equation}
\label{eq:solution_eig}
    \Theta^* = -\sum_{m=1}^M \frac{1}{\sigma_m + \lambda}\, u_m u_m^T G^T.
\end{equation}
Without regularization, the component of $G^T$ along $u_m$ would be divided by $\sigma_m = \frac{1}{N} \|H u_m\|^2$, which is small when the combination $h u_m$ of basis functions nearly vanishes at all samples.
For the Gaussian kernel, the eigenvalues of $K$ decay rapidly, so that these components would amplify the sampling noise in $G$.
The regularization replaces $1/\sigma_m$ by $1/(\sigma_m + \lambda)$, which leaves the components with $\sigma_m \gg \lambda$ almost unchanged and damps those with $\sigma_m \ll \lambda$ by the factor $\sigma_m / (\sigma_m + \lambda)$.
Hence $\lambda$ acts as a soft threshold on the spectrum of $K$ and trades the variance of the estimator for a bias toward zero.
Since $\sigma_1 \leq \|K\|_F \leq \sqrt{M} \sigma_1$, choosing $\lambda$ proportional to $\|K\|_F$, as in Section~\ref{subsec:training}, places this threshold relative to the largest eigenvalue, independently of the scale of $K$.
A spectral-filter interpretation of NKSME is given in the supplementary material.

\paragraph{Remark (Comparison with Stein Gradient Estimators).}
The Stein gradient estimator and its spectral extension~\cite{li2018gradient,shi2018spectral,zhou2020nonparametric} also solve the empirical score matching problem in an RKHS, with kernels centered at the samples and a regularization on the spectrum of the kernel matrix, but they estimate the score of a single distribution, mainly at its own samples.
In contrast, we use NKSME to estimate the scores of two distributions, the generated and the target one, in a common basis, and only their difference enters the training, evaluated at the generated samples.

\subsection{Training with NKSME}
\label{subsec:training}
\paragraph{Score Estimators for the Target and Generated Distributions.}
At each iteration, we have the generated samples $x_i = f_{\theta}(\epsilon_i)$, $i = 1, \dots, N_q$, and the target samples $y_k \sim p$, $k = 1, \dots, N_p$, so that $N = N_q$ in~\eqref{eq:sample_mean}.
Applying NKSME of Section~\ref{subsec:kernel_score_matching} to the generated samples, \ie, with $z_k = x_k$ and $N = N_q$, and to the target samples, \ie, with $z_k = y_k$ and $N = N_p$, we obtain the estimators $\hat{s}_q = h \Theta_q^*$ and $\hat{s}_p = h \Theta_p^*$ of $\nabla \log q$ and $\nabla \log p$, where
\begin{equation}
\label{eq:theta_pq}
\begin{aligned}
    \Theta_q^* &= -(K_q + \lambda_q I)^{-1}G_q^T, \\
    \Theta_p^* &= -(K_p + \lambda_p I)^{-1}G_p^T,
\end{aligned}
\end{equation}
and the subscripts indicate that $H$, $K$, $G$ and the regularization parameter $\lambda$ are computed from the generated samples and from the target samples, respectively.
Both estimators use the same basis functions $h = (h_1, \dots, h_M)$, which we specify next.

\paragraph{The Choice of RKHS.}
We choose the basis functions $h_j(x) = \psi(x - c_j)$, $j = 1, \dots, M$, for a translation-invariant kernel $\psi$ and centers $c_1, \dots, c_M \in \mathbb{R}^D$, where the number of centers satisfies $M \leq \min(N_p, N_q)$.
For simplicity, we focus on the Gaussian kernel $\psi = k_{\tau}$ with $k_{\tau}(x) = \exp(-\|x\|^2/\tau)$ and bandwidth $\tau > 0$ throughout the rest of this work.
We emphasize that the same basis $h$ is used for both $\hat{s}_p$ and $\hat{s}_q$.
Consequently, both estimators lie in the same space $\mathcal{H}^D$, and the estimated score difference $\hat{s}_q - \hat{s}_p = h(\Theta_q^* - \Theta_p^*)$ is a single element of this space.
Since NKSME is defined on all of $\mathbb{R}^D$, $\hat{s}_p$ can be evaluated at the generated samples, which are not among the target samples.

A key advantage of NKSME is that the space in which the scores are approximated can be chosen flexibly and kept small.
We restrict the number of centers to $M \leq \min(N_p, N_q)$, and in some cases $M \ll \min(N_p, N_q)$, in order to reduce the computation.
The linear systems in~\eqref{eq:theta_pq} are of size $M \times M$, so that with few centers they are cheap to form and to solve, as analyzed below.
More centers than samples would not help either, since $K_p$ and $K_q$ are built from $N_p$ and $N_q$ samples and thus have rank at most $\min(M, N_p)$ and $\min(M, N_q)$, respectively.

Specifically, the centers are drawn at random from the current mini-batches, $\lfloor M/2 \rfloor$ of them among the generated samples and the others among the target samples, and they are redrawn at every iteration.
The two halves play complementary roles.
The centers at the generated samples resolve the region where the score difference is evaluated, whereas those at the target samples cover the region where the data lie, even when the two distributions overlap little.
Other choices of the basis are possible, in which all centers are drawn among the generated samples only or among the target samples only.
These choices are compared in the ablation studies of Section~\ref{subsec:exp_ablation}.

\paragraph{The Choice of Hyperparameters.}
The bandwidth is set to
\begin{equation*}
    \tau = \kappa \cdot \frac{1}{N_q N_p} \sum_{i = 1}^{N_q} \sum_{k = 1}^{N_p} \|x_i - y_k\|^2,
\end{equation*}
\ie, a temperature parameter $\kappa > 0$ times the average squared distance between the generated and the target samples.
Since $\tau$ is computed from the current mini-batches, the bandwidth adapts to the scale of the two distributions and to the distance between them as the generated distribution changes during training.
The regularization parameters are set to $\lambda_q = \lambda_0 \|K_q\|_F$ and $\lambda_p = \lambda_0 \|K_p\|_F$, respectively, with a relative regularization factor $\lambda_0 > 0$.
Since $\tau$ scales with the squared distances, $K$ and hence $\lambda_q$ and $\lambda_p$ are invariant to a rescaling $x \mapsto a x$ of the generated and target samples, while $G$, $\Theta^*$ and the estimated score scale by $1/a$, consistently with the true score.
The only hyperparameters are thus the temperature $\kappa$ and the relative regularization factor $\lambda_0$, which we set to $\lambda_0 = 10^{-6}$.

\paragraph{Estimation of the Gradients in Stochastic Training.}
With the basis, the bandwidth and the regularization parameters chosen, both score estimators are fully determined.
By~\eqref{eq:difference_of_score}, the gradient $\frac{\partial L_{\theta}}{\partial x}$ at the generated samples in~\eqref{eq:sample_mean} is then estimated by $g_i \triangleq \hat{s}_q(x_i) - \hat{s}_p(x_i)$, $i = 1, \dots, N_q$.
Since $H_q$ contains the values of the basis functions at the generated samples, $h(x_i)$ is the $i$-th row of $H_q$.
Hence all the estimates are obtained by a single matrix product without additional kernel evaluations, \ie, $(g_1, \dots, g_{N_q})^T = H_q (\Theta_q^* - \Theta_p^*)$ with $\Theta_q^*$ and $\Theta_p^*$ given in~\eqref{eq:theta_pq}.
Since $K_q + \lambda_q I$ and $K_p + \lambda_p I$ are symmetric and positive definite, $H_q \Theta_q^*$ and $H_q \Theta_p^*$ are computed by Cholesky factorizations followed by triangular solves, without forming the inverses in~\eqref{eq:theta_pq}, as detailed in the supplementary material.

\paragraph{Well-Posedness of the Update.}
When $p$ and $q$ are concentrated on low-dimensional sets with little overlap, as is typical for images, the KL divergence~\eqref{eq:loss_function} can be infinite and its gradient~\eqref{eq:difference_of_score} undefined.
Our training procedure, however, never evaluates the KL divergence itself, but only the estimated score difference $\hat{s}_q - \hat{s}_p$ at the generated samples.
As shown in Section~\ref{subsec:kernel_score_matching}, for any finite set of samples and any $\lambda > 0$, NKSME is the unique solution of~\eqref{eq:matrix_score_matching}, and it is a finite linear combination of Gaussian kernels.
It is therefore finite and smooth on all of $\mathbb{R}^D$, even where the true score does not exist.
The kernel and the regularization thus make the update well defined by restricting the class of estimators, while the score matching objective still targets $\nabla \log p$ and $\nabla \log q$ whenever they exist.

\paragraph{Training Algorithm and Its Computational Complexity.}
Algorithm~\ref{alg:train} summarizes the training procedure.
Its computational cost is analyzed in the supplementary material, and we summarize the results here.
For $N_q = N_p = N$, computing the update directions with NKSME, including the two Cholesky factorizations of $M \times M$ matrices, costs $O(M^2 N + MND)$ time and $O(MN + ND)$ memory per iteration.
For a fixed number $M$ of centers, the cost thus grows only linearly with the number $N$ of samples.
This is the benefit of the small space chosen above: with $M \ll N$, the cost of NKSME grows nearly linearly with $N$, which makes large problems affordable, \cf Section~\ref{subsec:exp_image}.

\begin{algorithm}[t]
\caption{Training a one-step generator with NKSME}
\label{alg:train}
\begin{algorithmic}[1]
\Require dataset $\mathcal{D}$ of samples from the target distribution $p$, noise distribution $p_\epsilon$, generator $f_\theta$, sample sizes $N_q$ and $N_p$, number of centers $M$, temperature $\kappa$, relative regularization factor $\lambda_0$, optimizer
\Function{KernelMat}{$z_{1:N}$; $c_{1:M}$; $\tau$}
    \State $h_j(x) \gets \exp(-\|x - c_j\|^2/\tau)$, \ $j = 1,\dots,M$
    \State $H_{kj} \gets h_j(z_k)$, \ $K \gets \frac{1}{N} H^T H$
    \State $G_{dj} \gets \frac{1}{N}\sum_{k=1}^{N} \frac{\partial h_j}{\partial x^d}(z_k)$
    \State \Return $H$, $K$, $G$
\EndFunction
\For{$t = 0, 1, 2, \dots$}
    \State Sample $\epsilon_i \sim p_\epsilon$ and set $x_i \gets f_\theta(\epsilon_i)$, \ $i = 1,\dots,N_q$\label{alg:line:sample}
    \State Draw $y_k$ from $\mathcal{D}$, \ $k = 1,\dots,N_p$
    \State $c_{1:M} \gets$ $\lfloor M/2 \rfloor$ random $x_i$ and $\lceil M/2 \rceil$ random $y_k$\label{alg:line:centers}
    \State $\tau \gets \kappa \cdot \frac{1}{N_q N_p} \sum_{i, k} \|x_i - y_k\|^2$
    \State $H_q, K_q, G_q \gets \Call{KernelMat}{x_{1:N_q}; c_{1:M}; \tau}$
    \State $\cdot, K_p, G_p \gets \Call{KernelMat}{y_{1:N_p}; c_{1:M}; \tau}$\label{alg:line:kernelp}
    \State $\lambda_q \gets \lambda_0 \|K_q\|_F$, \ $\lambda_p \gets \lambda_0 \|K_p\|_F$
    \State $W_q \gets -H_q (K_q + \lambda_q I)^{-1} G_q^T$ \Comment{Cholesky}
    \State $W_p \gets -H_q (K_p + \lambda_p I)^{-1} G_p^T$ \Comment{Cholesky}
    \State $(g_1, \dots, g_{N_q})^T \gets W_q - W_p$\label{alg:line:g} \Comment{no gradient}
    \State $\widehat{\nabla}_{\theta} \mathcal{L} \gets \frac{1}{N_q}\sum_{i=1}^{N_q} g_i^T \frac{\partial f_\theta}{\partial \theta}(\epsilon_i)$\label{alg:line:grad} \Comment{Eq.~\eqref{eq:sample_mean}}
    \State Update $\theta$ by the optimizer with $\widehat{\nabla}_{\theta} \mathcal{L}$\label{alg:line:update}
\EndFor
\State \Return $f_\theta$
\end{algorithmic}
\end{algorithm}

\subsection{Relation to Other Score Estimators}
\label{subsec:relation}

The procedure above separates the training objective from the score estimator. The update direction is the score difference of the KL divergence~\eqref{eq:loss_function}, and any score estimator can be used.
We favor NKSME for two reasons.
First, it is accurate, since it targets the scores of the unsmoothed distributions and uses the kernel only to define the space of candidate score functions.
Second, it is efficient, since its small space keeps the cost nearly linear in the number of samples.
We give two examples of other kernel-based score estimators below.

\paragraph{Kernel Density Plug-in Estimators.}
A simpler estimator plugs a kernel density estimator (KDE)~\cite{rosenblatt1956remarks,parzen1962estimation} into the score function.
With samples $z_1, \dots, z_N \sim r$, the estimator $\hat{r}(x) = \frac{1}{N} \sum_{i=1}^N k_{\tau}(x - z_i)$ approximates the smoothed density $r_{\tau} = r * k_{\tau}$, which gives
\begin{equation*}
    \hat{s}(x) = \frac{\nabla \hat{r}(x)}{\hat{r}(x)} = \frac{\sum_{i=1}^N \nabla k_{\tau}(x - z_i)}{\sum_{i=1}^N k_{\tau}(x - z_i)}.
\end{equation*}
Using it for both $p$ and $q$ amounts to gradient descent on the smoothed objective $\int \log \frac{q_{\tau}(x)}{p_{\tau}(x)} \, dq(x)$, which does not resolve structure below the kernel bandwidth~\cite{cao2026gradient,estebancasadevall2026kernel,brown2026second,stephanovitch2026convergence}.
Some work trains generators directly with this plug-in score difference~\cite{franz2026drifting,lai2026unified}.

\paragraph{Drifting Models.}
Drifting models~\cite{deng2026generative} move each generated sample $x$ along the drifting field $V_{p,q}(x) = V_p(x) - V_q(x)$, where $V_r(x) = \sum_{i} k(x - z_i)(z_i - x) / \sum_{i} k(x - z_i)$ for samples $z_i \sim r$.
For the Gaussian kernel $k_{\tau}(x) = \exp(-\|x\|^2/\tau)$, $V_r = \frac{\tau}{2} \nabla \log \hat{r}$, so that $V_{p,q}$ is a positive multiple of the KDE plug-in score difference~\cite{lai2026unified,turan2026generative,cao2026gradient,estebancasadevall2026kernel}.
For the Laplace kernel $\exp(-\|x\|/\tau)$, the default of~\cite{deng2026generative}, $V_r$ is no longer a plug-in score but a positive multiple of the score of a KDE with the kernel $(1 + \|x\|/\tau) \exp(-\|x\|/\tau)$, so that $V_{p,q}$ approximates the score difference up to positive weights and remains effective.
Our method instead estimates the score difference by score matching.
The drifting field costs $O(N^2 D)$ time and $O(N^2 + ND)$ memory per iteration for $N_q = N_p = N$, as analyzed in the supplementary material, and a low-rank approximation of the kernel~\cite{falahati2026driftxpress} reduces this cost, which remains quadratic in $N$, whereas that of NKSME is nearly linear in $N$.

\subsection{Implementation in Image Generation}
\label{subsec:conditional}

For image generation, we apply the training procedure of Section~\ref{subsec:training} in a feature space and, for class-conditional generation, with class labels.

\paragraph{Generator Training in Feature Space.}
As in the drifting model~\cite{deng2026generative}, the training procedure extends directly to the feature space of fixed feature maps $\phi_\ell$, \eg, at multiple layers and locations of an encoder, by minimizing $\sum_\ell \mathrm{KL}\big((\phi_\ell)_* q \,\|\, (\phi_\ell)_* p\big)$, where NKSME is applied separately to each feature map, with its own bandwidth and regularization parameters.
Accordingly, the feature-space version of Algorithm~\ref{alg:train} replaces $x_i$ and $y_k$ by $\phi(x_i)$ and $\phi(y_k)$ in lines~\ref{alg:line:centers}--\ref{alg:line:kernelp}, and $f_\theta$ by $\phi \circ f_\theta$ in line~\ref{alg:line:grad}, \ie, it backpropagates $g_i$ through $\phi$.
The feature extractors are used only during training.

As feature extractors, we use pre-trained self-supervised models~\cite{he2020momentum,chen2020simple,simeoni2025dinov3}, which need not be pre-trained on each target dataset.
In feature space, we adopt the normalization of the features and of the update direction from the implementation of the drifting model~\cite{deng2026generative,deng2026driftingcode}, as described in the supplementary material.

\paragraph{Grouping and Batching.}
Algorithm~\ref{alg:train} describes a single problem of $N_q$ generated and $N_p$ target samples.
As in the batching of the drifting model~\cite{deng2026generative}, a mini-batch can instead consist of $N_g$ groups, for each of which we carry out lines~\ref{alg:line:sample}--\ref{alg:line:g} independently, with its own kernel centers, bandwidth and regularization parameters.
The gradient in line~\ref{alg:line:grad} is then averaged over all groups and samples, and $\theta$ is updated once in line~\ref{alg:line:update}, so that the effective batch size is $B = N_g N_q$, with $N_g N_q$ generated and $N_g N_p$ target samples.
For unconditional generation, a group can be the global mini-batch of all GPUs ($N_g = 1$) or a part of it.

\paragraph{Class-Conditional Generation.}
When the data are labeled, the generator $f_\theta(\epsilon, c)$ takes the class label $c$ as an additional input, and we minimize the expected KL divergence $\sum_c \pi_c \, \mathrm{KL}\big(q_\theta(\cdot \mid c) \,\|\, p(\cdot \mid c)\big)$ between the generated and target distributions of each class, with class probabilities $\pi_c$.
By the same argument as in Section~\ref{subsec:kl_loss}, the gradient of each term is determined by the score difference $\nabla \log q(x \mid c) - \nabla \log p(x \mid c)$ at the generated samples of class $c$.
We thus sample $N_g$ class labels at each iteration, and each group contains the samples of one class, \ie, $x_i = f_\theta(\epsilon_i, c)$ and $y_k$ drawn from the data of class $c$.
Classifier-free guidance~\cite{ho2021classifier} can also be incorporated into training, as described in the supplementary material.

\section{Numerical Experiments}
\label{sec:exp}

We evaluate the NKSME-based model on two-dimensional toy distributions (Section~\ref{subsec:exp_2d}) and on unconditional (Section~\ref{subsec:exp_image}) and class-conditional (Section~\ref{subsec:exp_cond}) generation on CIFAR-10, and ablate its design choices (Section~\ref{subsec:exp_ablation}).
We compare it with two baselines that share its generator and pipeline and differ only in the update direction.
\begin{itemize}
    \item \emph{Drifting}, with the Laplace kernel $\exp(-\|x - y\| / \tau)$ and $\tau = \kappa \sqrt{D}$~\cite{deng2026generative}.
    \item \emph{KDE plug-in} (Section~\ref{subsec:relation}), \ie, drifting with the Gaussian kernel $\exp(-\|x - y\|^2 / \tau)$ and $\tau = \kappa D$.
\end{itemize}
Here $\kappa$ is a temperature and $D$ the dimension of the data or of the normalized features.
Further details and results are given in the supplementary material.

\subsection{Two-Dimensional Toy Distributions}
\label{subsec:exp_2d}

\begin{figure}[t]
    \centering
    \includegraphics[width=0.245\linewidth]{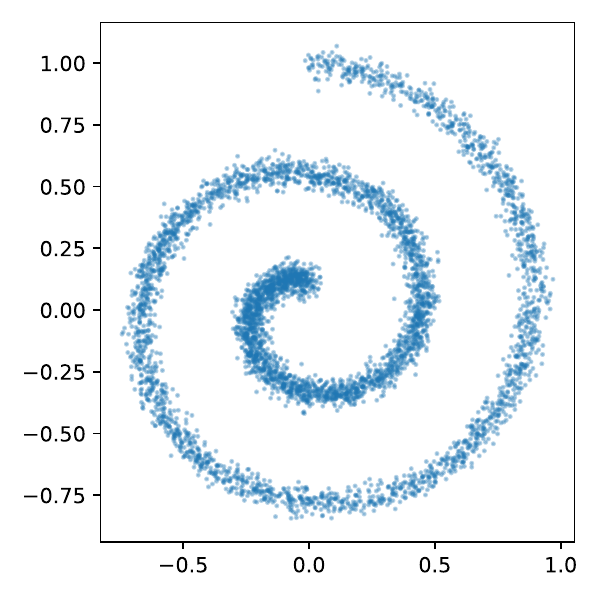}\hfill
    \includegraphics[width=0.245\linewidth]{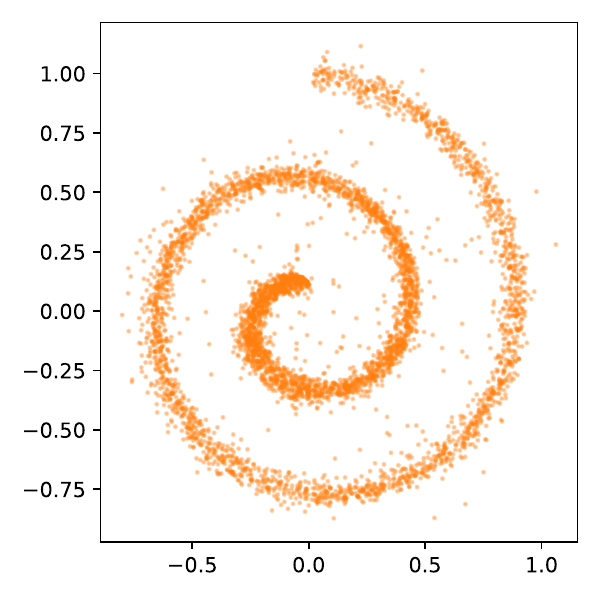}\hfill
    \includegraphics[width=0.245\linewidth]{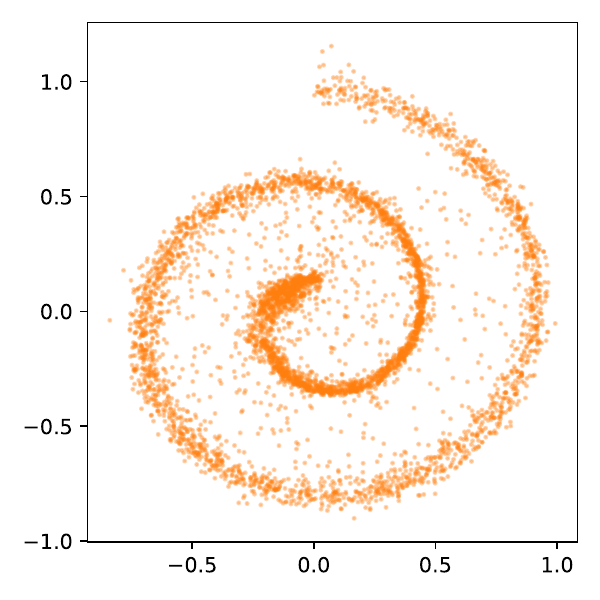}\hfill
    \includegraphics[width=0.245\linewidth]{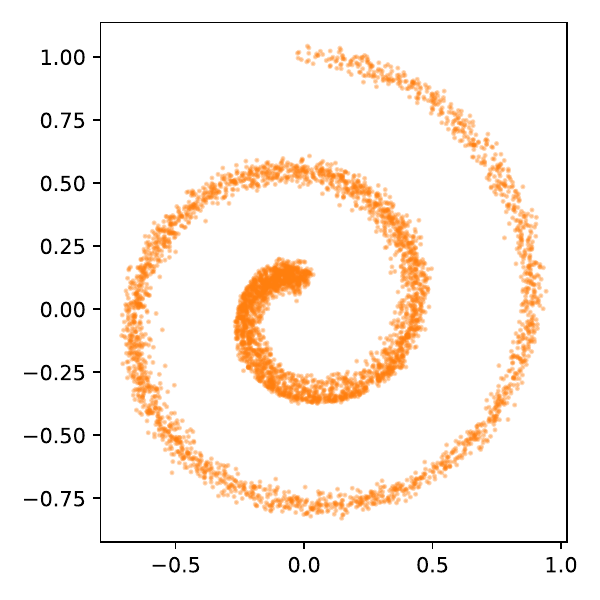}\\[1pt]
    \includegraphics[width=0.245\linewidth]{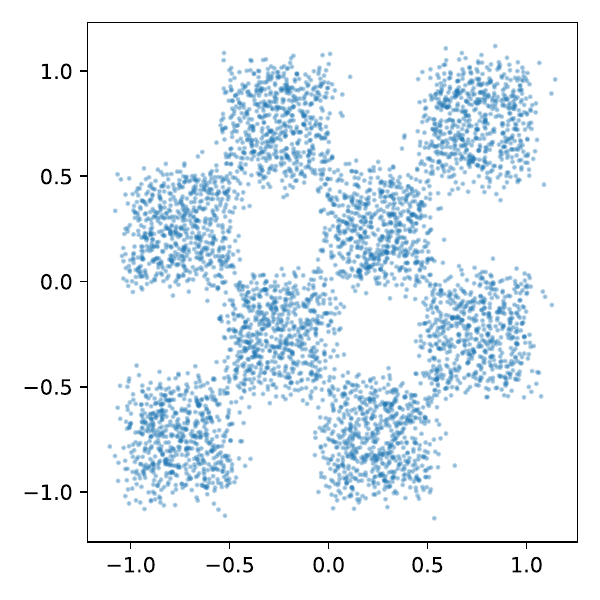}\hfill
    \includegraphics[width=0.245\linewidth]{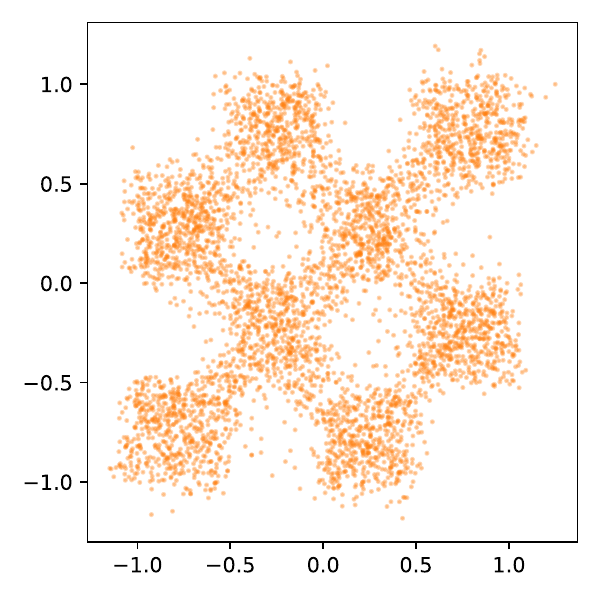}\hfill
    \includegraphics[width=0.245\linewidth]{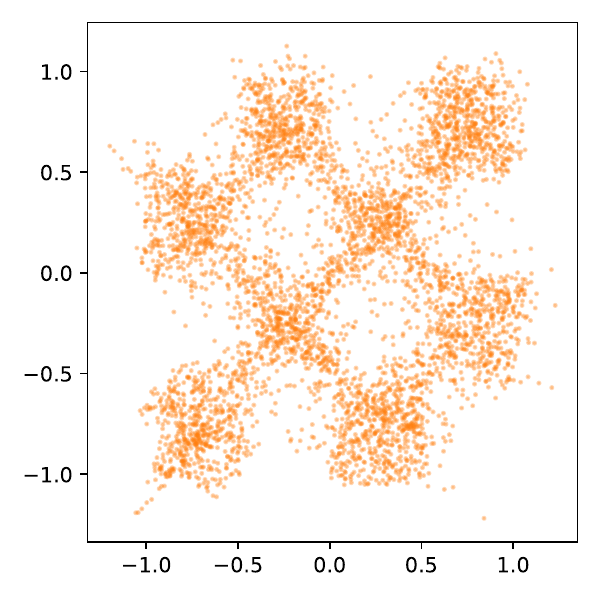}\hfill
    \includegraphics[width=0.245\linewidth]{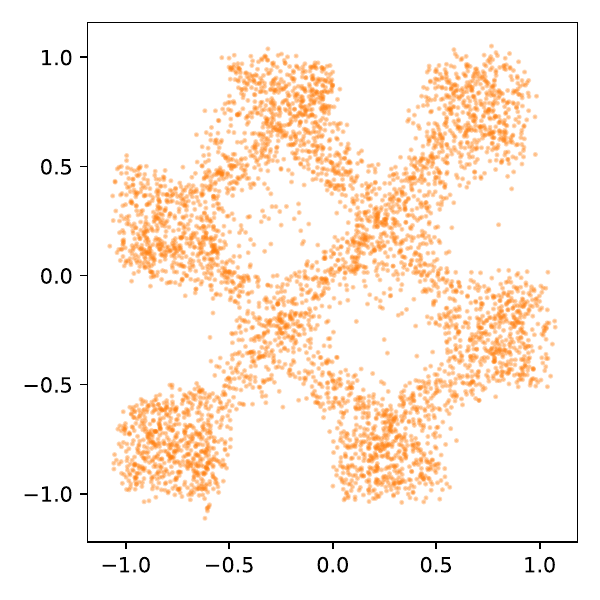}
    \caption{Samples on the Swiss roll (top row) and the checkerboard (bottom row). From left to right: the target distribution, Drifting, KDE plug-in and the NKSME-based model.}
    \label{fig:2d}
\end{figure}

We first illustrate that the NKSME-based model copes with two standard two-dimensional toy distributions, the Swiss roll and the checkerboard.
All methods are applied directly in the data space and train the same MLP generator with batch size $500$ until convergence.
As shown in Figure~\ref{fig:2d}, the NKSME-based model follows both arms of the Swiss roll along their whole length, including its inner end, and recovers the cells of the checkerboard.
Unlike the baselines, it places almost no samples where the target density vanishes, \eg, between the arms or in the empty cells.
This is consistent with the zero-forcing behavior of the unsmoothed $\mathrm{KL}(q \,\|\, p)$, whereas the kernel-smoothed target density of the drifting field remains positive there.

\subsection{Unconditional Image Generation on CIFAR-10}
\label{subsec:exp_image}

We next evaluate the NKSME-based model on unconditional image generation on CIFAR-10~\cite{krizhevsky2009learning}, which consists of $50{,}000$ training images of resolution $32 \times 32$ in $10$ classes.
All image experiments are run on one node with two AMD EPYC 9655 processors ($96$ cores, $2.6$~GHz each) and eight NVIDIA H200 SXM5 GPUs with $141$~GB of memory each.
Our implementation builds on the official code release of the drifting model and open-source implementations~\cite{deng2026generative,deng2026driftingcode,driftin2026,falahati2026driftxpress}.

\paragraph{Generator.}
The generator is a UNet that follows the architecture of DDPM with about $38$M parameters~\cite{ronneberger2015u,ho2020denoising,driftin2026}.
It always operates in pixel space, without a latent autoencoder.
Its input is Gaussian noise $\epsilon \sim \mathcal{N}(0, I)$ of size $3 \times 32 \times 32$, and its output, obtained in a single forward pass, is an RGB image of the same size, so that $C = D = 3072$.

\paragraph{Feature Encoders.}
As described in Section~\ref{subsec:conditional}, the loss is computed in the feature space of a frozen encoder at multiple layers and spatial locations~\cite{deng2026generative}, and NKSME is applied separately to each feature map and location.
The encoders are used only during training, so that sampling requires a single evaluation of the generator.
We use the following two encoders.
\begin{itemize}
    \item \emph{DINOv3 ViT-B/16} with a small feature set, taken from the blocks $3$, $6$, $9$ and $12$ at input size $112 \times 112$~\cite{simeoni2025dinov3,falahati2026driftxpress}. With only $113$ feature locations, it is efficient, and we also use it in the ablation studies.
    \item \emph{MAE-640}, the pixel-space ResNet encoder of the drifting model, with features taken from the stem, the four stages and every second residual block at input size $256 \times 256$~\cite{he2022masked,deng2026generative,deng2026driftingcode}. Its many multi-scale feature maps give a higher sample quality, at a higher computational cost.
\end{itemize}

\paragraph{Settings and Evaluation Criterion.}
At each feature location, NKSME is applied either to a single group of all $N_q = N_p = 4096$ generated and real samples of the global mini-batch of all GPUs, with $M = 256$ centers and the three temperatures $\kappa \in \{0.4, 0.8, 2\}$, or to $N_g = 8$ groups of $N_q = N_p = 512$ samples, one per GPU, with $M = 128$ centers and $\kappa \in \{2, 6, 16\}$, where the temperatures are combined as in the drifting model~\cite{deng2026generative}.
Both baselines are applied to the normalized features with the three temperatures $\kappa \in \{0.02, 0.05, 0.2\}$ of~\cite{deng2026generative,deng2026driftingcode}, and with the same two groupings.
The smaller groups alleviate the computational cost of the drifting field, which grows quadratically with the group size and rapidly with the complexity of the feature encoder, \eg, with the many high-dimensional feature maps of MAE-640.
We evaluate sample quality by the Fr\'echet Inception distance (FID) against the training set and the Inception Score (IS), both computed with $50{,}000$ generated samples~\cite{heusel2017gans,salimans2016improved}.

\begin{table}[t]
    \centering
    \caption{FID ($\downarrow$), Inception Score (IS, $\uparrow$) and wall-clock time per training step (s, $\downarrow$) of unconditional image generation on CIFAR-10 with a single network evaluation, for different feature encoders, where $N_g$ is the number of groups, $N_q = N_p$ the number of generated and real samples per group (Section~\ref{subsec:conditional}) and $M$ the number of centers of NKSME. All methods use the same generator and $20{,}000$ training steps, and ``--'' marks quantities that do not apply. The best FID for each grouping and encoder is in bold. $^\ast$Not trained because of its computational cost; only the time per step is measured.}
    \label{tab:cifar}
    \small
    \setlength{\tabcolsep}{1.4pt}
    \setlength{\aboverulesep}{0.3ex}
    \setlength{\belowrulesep}{0.4ex}
    \begin{tabular}{@{}cccccccccc@{}}
        \toprule
         & & & & \multicolumn{3}{c}{DINOv3 ViT-B/16} & \multicolumn{3}{c}{MAE-640} \\
        \cmidrule(lr){5-7} \cmidrule(lr){8-10}
        Method & $N_g$ & $N_q$ & $M$ & FID$\downarrow$ & IS$\uparrow$ & Time$\downarrow$ & FID$\downarrow$ & IS$\uparrow$ & Time$\downarrow$ \\
        \midrule
        \multirow{2}{*}{Drifting~\cite{deng2026generative}} & $8$ & $512$ & -- & \textbf{5.12} & 9.83 & 0.18 & 4.83 & 9.70 & 1.70 \\
         & $1$ & $4096$ & -- & \textbf{3.55} & 9.91 & 0.28 & --$^\ast$ & --$^\ast$ & 14.36 \\
        \midrule
        \multirow{2}{*}{\makecell{KDE\\plug-in}} & $8$ & $512$ & -- & 5.93 & 10.23 & 0.18 & \textbf{4.67} & 9.80 & 1.72 \\
         & $1$ & $4096$ & -- & 3.75 & 10.06 & 0.28 & --$^\ast$ & --$^\ast$ & 14.39 \\
        \midrule
        \multirow{2}{*}{\makecell{NKSME\\(ours)}} & $8$ & $512$ & $128$ & 6.85 & 9.78 & 0.18 & 6.08 & 9.15 & 2.15 \\
         & $1$ & $4096$ & $256$ & \textbf{3.55} & 10.20 & 0.20 & \textbf{3.41} & 9.69 & 4.31 \\
        \bottomrule
    \end{tabular}
\end{table}

\paragraph{Results.}
Table~\ref{tab:cifar} reports the results of all methods for each encoder.
Larger groups markedly improve all three methods, while our NKSME-based model benefits more than both the baselines.
Moreover, the NKSME-based model keeps the cost of a larger group affordable, whereas the cost of the baselines grows fast with the group size.
With MAE-640, a single group takes about $14.4$~s per training step for both baselines, which makes their training impractical, whereas the NKSME-based model takes $4.31$~s and achieves the best FID, $3.41$ against $4.67$ for the best baseline with eight groups.
With DINOv3 ViT-B/16, where all methods can afford a single group, the NKSME-based model matches the FID of the best baseline, $3.55$, and is faster, $0.20$~s against $0.28$~s per step.
The NKSME-based model thus has more potential to scale to larger batches.

\subsection{Class-Conditional Image Generation}
\label{subsec:exp_cond}

Next, we apply the class-conditional training of Section~\ref{subsec:conditional} to CIFAR-10.
Conditional generation lets the user control the generated content, \eg, through class labels or text, and this experiment demonstrates that the NKSME-based model applies to it, as a first step toward larger datasets such as ImageNet~\cite{deng2009imagenet}.

\paragraph{Settings.}
The generator takes the class label as an additional input, whose embedding is added to the embedding of its fixed time input.
Following~\cite{deng2026generative,deng2026driftingcode}, each mini-batch consists of $N_g$ class blocks of $N_p$ real images of one class and $N_q = N_p$ generated samples with the same label, to which NKSME is applied separately.
We consider two groupings for all methods, $N_g = 8$ blocks of $N_q = 512$ samples and a single block of $N_q = 4096$ samples, with $M = 128$ and $M = 256$ centers and the temperatures $\kappa \in \{2, 6, 16\}$ and $\kappa \in \{0.8, 2, 6\}$ for NKSME, respectively.
All other settings are those of Section~\ref{subsec:exp_image}.

\paragraph{Results.}
Table~\ref{tab:cifar_cond} reports the results of the three methods, which use the same class blocks.
With a single block and DINOv3 ViT-B/16, the NKSME-based model achieves the best FID and IS, $2.31$ and $10.47$, against $3.36$ and $3.18$ in FID for the baselines, and is faster, $0.21$~s against $0.30$~s and $0.29$~s per step, whereas with eight blocks its FID is slightly worse.
With MAE-640, a single block is too expensive for the baselines, whereas the NKSME-based model trains on it at $4.31$~s per step and achieves the best FID, $2.29$, against $2.45$ for the best baseline with eight blocks.

\begin{table}[t]
    \centering
    \caption{FID ($\downarrow$), IS ($\uparrow$) and time per training step (s, $\downarrow$) of class-conditional image generation on CIFAR-10, as in Table~\ref{tab:cifar}, where each group contains the samples of one class. The best FID for each grouping and encoder is in bold. $^\ast$Not trained because of its computational cost; only the time per step is measured.}
    \label{tab:cifar_cond}
    \small
    \setlength{\tabcolsep}{1.2pt}
    \setlength{\aboverulesep}{0.3ex}
    \setlength{\belowrulesep}{0.4ex}
    \begin{tabular}{@{}cccccccccc@{}}
        \toprule
         & & & & \multicolumn{3}{c}{DINOv3 ViT-B/16} & \multicolumn{3}{c}{MAE-640} \\
        \cmidrule(lr){5-7} \cmidrule(lr){8-10}
        Method & $N_g$ & $N_q$ & $M$ & FID$\downarrow$ & IS$\uparrow$ & Time$\downarrow$ & FID$\downarrow$ & IS$\uparrow$ & Time$\downarrow$ \\
        \midrule
        \multirow{2}{*}{Drifting~\cite{deng2026generative}} & $8$ & $512$ & -- & \textbf{3.27} & 10.27 & 0.18 & \textbf{2.45} & 10.13 & 1.71 \\
         & $1$ & $4096$ & -- & 3.36 & 9.93 & 0.30 & --$^\ast$ & --$^\ast$ & 14.36 \\
        \midrule
        \multirow{2}{*}{\makecell{KDE\\plug-in}} & $8$ & $512$ & -- & 3.40 & 10.45 & 0.18 & 2.48 & 10.22 & 1.71 \\
         & $1$ & $4096$ & -- & 3.18 & 10.06 & 0.29 & --$^\ast$ & --$^\ast$ & 14.39 \\
        \midrule
        \multirow{2}{*}{\makecell{NKSME\\(ours)}} & $8$ & $512$ & $128$ & 3.68 & 10.45 & 0.18 & 2.93 & 10.01 & 1.88 \\
         & $1$ & $4096$ & $256$ & \textbf{2.31} & 10.47 & 0.21 & \textbf{2.29} & 9.97 & 4.31 \\
        \bottomrule
    \end{tabular}
\end{table}

\subsection{Ablation Studies}
\label{subsec:exp_ablation}

Finally, we ablate the main design choices of the NKSME-based model on unconditional CIFAR-10 generation with the DINOv3 ViT-B/16 encoder, a single group of $N_q = N_p = 4096$ samples ($N_g = 1$) and $M = 128$ centers, varying one setting at a time from this default, and report the results in Table~\ref{tab:ablation}.

\paragraph{Kernel Centers.}
We draw all $M$ centers among the generated samples (generated) or among the real samples (real), instead of half among each (mix).
As discussed in Section~\ref{subsec:training}, the centers at the generated samples resolve the region where the score difference is evaluated, whereas those at the real samples cover the region of the data.
Mixing the centers gives the best FID, $4.98$, against $6.92$ and $7.48$ with generated and real centers only, which indicates that both roles are needed.

\paragraph{Number of Centers.}
We vary the number of centers from $M = 16$ to $M = 128$.
More centers enlarge the space of candidate scores, at a cost that grows as $O(M^2 N + MND)$.
The FID decreases steadily from $7.75$ at $M = 16$ to $4.98$ at $M = 128$, and the IS increases slightly, so that within the tested range a larger space yields a better estimate of the score difference.

\paragraph{Regularization.}
We vary the relative regularization factor from $\lambda_0 = 5 \times 10^{-7}$ to $\lambda_0 = 10^{-5}$; for $\lambda_0 = 10^{-7}$, the matrices are already numerically singular and the Cholesky factorization fails in single precision.
A smaller $\lambda_0$ keeps more of the spectrum of $K$ (Section~\ref{subsec:kernel_score_matching}), at the price of a less stable estimator.
The default $\lambda_0 = 10^{-6}$ gives the best FID and IS.
Halving it raises the FID to $6.92$, whereas increasing it tenfold raises the FID slightly, to $5.09$, and lowers the IS to $9.69$, since stronger regularization filters out more eigendirections.

\paragraph{Temperature.}
We compare the default combination of the temperatures $\kappa \in \{0.4, 0.8, 2\}$, which set the bandwidth $\tau$ relative to the average squared distance between the generated and real samples, with each single temperature.
Every single temperature gives a worse FID than the combination, the best one being $\kappa = 0.8$ with $5.64$, against $4.98$ for the combination, which also gives the highest IS.
The bandwidths of different temperatures thus complement each other, as in the drifting model~\cite{deng2026generative}.

\begin{table}[t]
    \centering
    \caption{Ablation studies on unconditional CIFAR-10 generation with the DINOv3 ViT-B/16 encoder. The default setting of the NKSME-based model is marked by $^\dagger$, and the best FID and IS of each ablation are in bold.}
    \label{tab:ablation}
    \small
    \setlength{\tabcolsep}{4pt}
    \renewcommand{\arraystretch}{0.95}
    \begin{tabular}{@{}clcc@{}}
        \toprule
        Ablation & Setting & FID$\downarrow$ & IS$\uparrow$ \\
        \midrule
        \multirow{3}{*}{\makecell{Kernel\\centers}} & Generated & 6.92 & 9.52 \\
         & Real & 7.48 & \textbf{11.35} \\
         & Mix$^\dagger$ & \textbf{4.98} & 10.28 \\
        \midrule
        \multirow{4}{*}{\makecell{Number of\\centers $M$}} & $16$ & 7.75 & 9.98 \\
         & $32$ & 6.14 & 10.08 \\
         & $64$ & 5.71 & 10.25 \\
         & $128$$^\dagger$ & \textbf{4.98} & \textbf{10.28} \\
        \midrule
        \multirow{3}{*}{\makecell{Regularization\\$\lambda_0$}} & $5 \times 10^{-7}$ & 6.92 & 9.88 \\
         & $10^{-6}$$^\dagger$ & \textbf{4.98} & \textbf{10.28} \\
         & $10^{-5}$ & 5.09 & 9.69 \\
        \midrule
        \multirow{4}{*}{Temperature $\kappa$} & $0.4$ & 6.47 & 9.32 \\
         & $0.8$ & 5.64 & 9.53 \\
         & $2$ & 6.69 & 9.88 \\
         & $\{0.4, 0.8, 2\}$$^\dagger$ & \textbf{4.98} & \textbf{10.28} \\
        \bottomrule
    \end{tabular}
\end{table}

\section{Discussion}
\label{sec:conclusion}

Several directions could further improve the method.
First, replacing the closed-form solution by iterative spectral regularization~\cite{zhou2020nonparametric}, such as Landweber iteration, would avoid the linear solve and attain faster convergence rates, and its first iterate is an unnormalized kernel average of displacements, as in MMD gradient flows~\cite{arbel2019maximum}, which drifting normalizes by the kernel density.
Second, extending the theory of Nystr\"om and random-feature approximations~\cite{rudi2015less,rudi2017generalization} to our centers drawn from both distributions and our ridge on the coefficients would guide the choice of $M$, $\kappa$ and $\lambda_0$ through controlling the number of effective eigendirections of $K$.
Third, replacing the Gaussian kernel by a better kernel, \eg, a multi-scale kernel that combines several bandwidths, would provide both long-range attraction toward the data and fine-scale resolution within one estimator.

\section*{Use of LLMs}
Large language model assistants (Claude and GPT) were used to edit the text, search the literature, check derivations numerically and write parts of the code.
All content was verified by the authors, who take full responsibility for it.

{
    \small
    \bibliographystyle{ieeenat_fullname}
    \bibliography{ref}
}

\clearpage
\appendix
\section*{Supplementary Material}
\makeatletter
\@ifundefined{theorem}{%
\newtheorem{theorem}{Theorem}[section]
\newtheorem{assumption}[theorem]{Assumption}
\newtheorem{corollary}[theorem]{Corollary}
\newtheorem{lemma}[theorem]{Lemma}
\def\@begintheorem#1#2{\trivlist \item\relax{\bfseries #1\ #2.}\ \itshape}
\def\@opargbegintheorem#1#2#3{\trivlist \item\relax{\bfseries #1\ #2\ (#3).}\ \itshape}
}{}
\makeatother

\section{Related Works}
\label{sec:related}

\subsection{Generative Models}

\paragraph{Diffusion- and Flow-Based Models.}
Diffusion models~\cite{sohl2015deep,song2019generative,ho2020denoising,song2021score} learn the score of the data distribution at a continuum of noise levels and generate by reversing a noising process, while flow matching~\cite{lipman2023flow,liu2023flow,albergo2023building} regresses the velocity field of a path from noise to data.
Sampling requires integrating an SDE or ODE with many network evaluations, which better samplers~\cite{song2021denoising,karras2022elucidating} reduce but do not remove.

\paragraph{Distillation-Based Methods.}
These methods compress a pre-trained multi-step model into a few-step or one-step generator, \eg, by progressive distillation~\cite{salimans2022progressive}, consistency distillation~\cite{song2023consistency,lu2025simplifying}, or distribution matching~\cite{luo2023diff,yin2024one,zhou2024score}.
The latter train the student to match the teacher's distribution under a score-based divergence, such as a KL divergence between noise-perturbed distributions~\cite{luo2023diff,yin2024one} or a Fisher divergence~\cite{zhou2024score}, using the teacher's score for the target distribution and an auxiliary score network, trained online, for the student.
All of these methods require a pre-trained diffusion teacher, which must be trained before the one-step generator can be distilled from it.
In contrast, our method trains a one-step generator from scratch on data, without any teacher.

\paragraph{One-Step Methods Trained from Scratch.}
\emph{GANs}~\cite{goodfellow2014generative,arjovsky2017wasserstein,li2017mmd,binkowski2018demystifying,brock2019large,karras2019style,karras2020training} train the generator against a jointly trained discriminator, which provides its learning signal.
\emph{VAEs}~\cite{kingma2014auto,rezende2014stochastic,vahdat2020nvae} learn an encoder and a decoder by maximizing an evidence lower bound, which gives stable training and a structured latent space.
\emph{Normalizing flows}~\cite{rezende2015variational,dinh2015nice,dinh2017density,kingma2018glow} use invertible networks with tractable Jacobian determinants, which allows exact likelihood training.
\emph{Consistency training}~\cite{song2023consistency,song2024improved,lu2025simplifying} learns a consistency function that maps every point of a diffusion trajectory to its origin by enforcing self-consistency between adjacent noise levels on data, without distillation from a pre-trained teacher, which enables one-step generation.
\emph{Mean flows}~\cite{geng2025mean} learn the average velocity of a flow-matching path, so that a single network evaluation maps noise to data.
In contrast to these methods, which rely on an additional network, an architectural constraint, a learned consistency function or a learned velocity field, our method trains an unconstrained generator directly along a score difference that is computed in closed form.

\emph{Moment matching} networks~\cite{li2015generative,dziugaite2015training,zhou2025inductive} minimize the maximum mean discrepancy (MMD)~\cite{gretton2012kernel}, which compares the generated and real distributions through their kernel mean embeddings.
Our method instead uses kernels to estimate the score functions that define the gradient of the KL divergence.

\paragraph{Drifting Models and Their Variants.}
Drifting models~\cite{deng2026generative} evolve the push-forward distribution through a drifting field that vanishes when the two distributions coincide, and achieved a state-of-the-art one-step FID on ImageNet $256\times256$ at the time of their release; since then, one-step methods based on Wasserstein gradient flows of the Sinkhorn divergence~\cite{han2026one} or on reconstruction pre-training followed by distributional post-training~\cite{park2026are} have reported lower FIDs.
Subsequent works show that, for the Gaussian kernel, the drifting field equals the score difference of the kernel-smoothed data and generated distributions~\cite{lai2026unified,turan2026generative,cao2026gradient,estebancasadevall2026kernel}, \ie, drifting descends a smoothed KL divergence with KDE plug-in scores.
Follow-up works further study general radial kernels~\cite{lai2026unified}, non-Euclidean data~\cite{estebancasadevall2026kernel}, identifiability, \ie, whether a vanishing drifting field implies that the two distributions coincide~\cite{turan2026generative,lee2026identifiability}, Wasserstein gradient flow interpretations~\cite{gretton2026wasserstein,he2026sinkhorn}, the non-conservativeness of the drifting field~\cite{franz2026drifting}, convergence rates~\cite{balasubramanian2026finite,stephanovitch2026convergence}, second-order dynamics~\cite{brown2026second}, low-rank kernel approximations~\cite{falahati2026driftxpress}, learned feature spaces~\cite{zhang2026learning}, the bias of mini-batch estimates of the drifting field~\cite{zhang2026analytical} and lookahead updates~\cite{zhang2026lookahead}.
Drifting has also been applied to robot policies~\cite{koo2026drifting}, diffusion distillation~\cite{zhang2026teacher}, speech enhancement~\cite{xu2026speech,xu2026driftse} and Boltzmann sampling~\cite{cao2026onestep}.
We share this score-difference view but estimate the scores of the unsmoothed $p$ and $q$ by kernel score matching, avoiding the change of objective discussed above.

\subsection{Score Matching Methods}

Given samples from a distribution $r$, the score matching problem is to estimate its score function $\nabla \log r$.
Score matching~\cite{hyvarinen2005estimation} fits an estimator $\hat{s}$ by minimizing the Fisher divergence $\mathbb{E}_{X \sim r}\|\nabla \log r(X) - \hat{s}(X)\|^2$.
Existing estimators differ mainly in how $\hat{s}$ is parameterized.

\paragraph{Neural Networks.}
Parameterizing $\hat{s}$ by a neural network gives a highly expressive estimator that scales to high-dimensional data and generalizes across inputs, which has made neural score estimators the backbone of diffusion models~\cite{song2019generative,ho2020denoising,song2021score}.
Since score matching requires the trace of the Jacobian of $\hat{s}$, which is costly to evaluate for neural networks, they are trained in practice by denoising score matching~\cite{vincent2011connection}, which regresses the score of noise-perturbed data, or by sliced score matching~\cite{song2020sliced}, which replaces the trace by random projections.
However, a neural estimator must itself be trained by stochastic optimization.
When the distribution changes during training, as the generated distribution does in one-step generator training, the network has to track it through an inner optimization loop with an additional network~\cite{luo2023diff,yin2024one}, at a considerable computational cost.
Since our method re-estimates both scores at every training step, we do not use neural score estimators.

\paragraph{Nonparametric Methods.}
Nonparametric estimators avoid training altogether and compute the score directly from a batch of samples, which makes them favorable when the score must be re-estimated frequently.
The simplest one estimates the density by kernel density estimation (KDE)~\cite{rosenblatt1956remarks,parzen1962estimation} with a kernel $k_\tau$ of bandwidth $\tau$ and differentiates its logarithm, which gives a cheap kernel-weighted average of displacements.
This plug-in estimator, however, estimates the score of the smoothed distribution $r * k_\tau$ rather than that of $r$.
Generators have also been trained directly with the plug-in score difference of the data and generated distributions~\cite{franz2026drifting,lai2026unified}.
A closely related approach builds on Tweedie's formula~\cite{robbins1956empirical,efron2011tweedie}. For $Y = X + \sigma\xi$ with $X \sim r$ and an independent $\xi \sim \mathcal{N}(0, I_D)$, the score of the smoothed distribution $r_\sigma$ satisfies $\nabla \log r_\sigma(y) = (\mathbb{E}[X \mid Y=y] - y)/\sigma^2$, and replacing the posterior mean by its empirical counterpart recovers exactly the Gaussian KDE plug-in estimator.
With a suitably shrinking bandwidth, this empirical Bayes estimator attains near-optimal rates for the true score~\cite{wibisono2024optimal}, but for a fixed bandwidth it still targets the smoothed score, and it is tied to the Gaussian kernel.

Another line of nonparametric methods solves the score matching problem via reproducing kernel Hilbert spaces (RKHSs).
A first approach models the log-density $\log r$ as a function in an RKHS, which leads to kernel exponential families fitted by regularized score matching~\cite{sriperumbudur2017density}, together with low-rank and subsampled variants that reduce their cost~\cite{sutherland2018efficient,strathmann2015gradient}.
The score is then obtained indirectly, as the gradient of the fitted log-density, and these methods have been applied to density estimation and Hamiltonian Monte Carlo~\cite{sriperumbudur2017density,strathmann2015gradient,sutherland2018efficient}.

A second approach, closer to ours and which we refer to as nonparametric kernel score estimation, models the score $\nabla \log r$ directly as a vector-valued function in an RKHS, fitting each of its components instead of deriving them from a single log-density.
Examples include the Stein gradient estimator~\cite{li2018gradient}, its spectral extension~\cite{shi2018spectral}, and their unification as regularized nonparametric regression~\cite{zhou2020nonparametric}.
These estimators have mainly been used to estimate the score of a single implicit model distribution, \eg, to obtain the gradient of its entropy~\cite{li2018gradient,shi2018spectral}.

In contrast, the training of a one-step generator, whose entire training signal is the difference of two scores, imposes two requirements.
First, the scores of both the target and the generated distributions must be estimated from samples.
Second, the score of the target distribution must be evaluated at the generated samples, which are not among its own samples, so that the estimator must extrapolate to new points.
To our knowledge, existing estimators of this kind have not been used in such a setting.
NKSME meets both requirements.
It minimizes the regularized score matching objective over kernels centered at a random subset of the generated and target samples, which are shared by both estimators, and its closed-form solution is defined on the whole space.
Unlike the spectral extension~\cite{shi2018spectral}, it requires neither an eigenvalue decomposition nor a truncation of the eigenfunction expansion, but only Cholesky factorizations of small $M \times M$ matrices and matrix multiplications, which run efficiently in batches on GPUs.

\section{Computational Complexity}
\label{app:complexity}

We analyze the cost of computing the update directions $g_i = \hat{s}_q(x_i) - \hat{s}_p(x_i)$ in a training step of Algorithm~\ref{alg:train}, and the forward and backward passes through $f_\theta$ and the feature encoder are shared by all methods.
For simplicity, let $N_q = N_p = N$ be the number of generated samples and of data samples, let $M \leq N$ be the number of kernel centers, and let $D$ be the dimension of the space in which the kernel is evaluated, \ie, the data space or the feature space.
We consider the basis functions $h_j(x) = \exp(-\|x - c_j\|^2/\tau)$ of Section~\ref{subsec:training}, whose centers $c_1, \dots, c_M$ are drawn among the generated and the target samples and are shared by $\hat{s}_p$ and $\hat{s}_q$.

\paragraph{NKSME.}
Table~\ref{tab:complexity} lists the cost of each step for one distribution $r \in \{p, q\}$, whose samples $z_1, \dots, z_N \sim r$ and the centers are stacked as rows of $Z \in \mathbb{R}^{N \times D}$ and $C \in \mathbb{R}^{M \times D}$.
The kernel matrix $H$, with $H_{kj} = h_j(z_k)$, costs $O(MND)$, and so does the divergence term
\begin{equation*}
    G = -\frac{2}{N\tau}\left(Z^T H - C^T \operatorname{diag}(H^T \mathbf{1})\right).
\end{equation*}
The Gram matrix $K = \frac{1}{N} H^T H$ costs $O(M^2 N)$, and $\Theta^* = -(K + \lambda I)^{-1} G^T$ is obtained by a Cholesky factorization in $O(M^3)$ and triangular solves in $O(M^2 D)$.
All update directions are obtained as $(g_1, \dots, g_N)^T = H_q (\Theta_q^* - \Theta_p^*)$ in $O(MND)$, and the bandwidth $\tau$ and $\lambda = \lambda_0 \|K\|_F$ cost at most $O(MND)$ and $O(M^2)$, respectively.
Since $M \leq N$, the total cost is $O(M^2 N + MND)$ time and $O(MN + ND)$ memory.

\paragraph{Drifting and KDE plug-in.}
The two baselines of Section~\ref{sec:exp} differ from NKSME only in the update direction. Both compute the drifting field $V_{p,q}(x_i)$, with the Laplace kernel for the drifting model~\cite{deng2026generative} and with the Gaussian kernel for the KDE plug-in estimator, so that their costs are identical, and all other costs of a training step are the same as for NKSME.
For every generated sample $x_i$, the drifting field compares $x_i$ with all $N$ data samples and all $N$ generated samples.
It computes the two $N \times N$ matrices of pairwise squared distances, in $O(N^2 D)$ time, evaluates and normalizes the kernel weights, in $O(N^2)$ time, and forms the kernel-weighted averages of the differences between samples, in $O(N^2 D)$ time.
The total cost of both baselines is $O(N^2 D)$ time and $O(N^2 + ND)$ memory, and below, the drifting field refers to both baselines.

\paragraph{Comparison.}
Table~\ref{tab:complexity} summarizes the costs of NKSME and of the baselines.
The drifting field costs $O(N^2 D)$, whereas NKSME costs $O(MN(M + D))$, so that the cost of NKSME relative to that of the drifting field is of order $\frac{M}{N}\big(1 + \frac{M}{D}\big)$.
With all generated samples as centers, $M = N$, NKSME has the same memory footprint as the drifting field and an additional $O(N^3)$ term in time, which comes from forming $K$ and solving the linear system, so its relative overhead is of order $N / D$.
With fewer centers, NKSME is cheaper than the drifting field as soon as $M(M + D) < ND$.

In high-dimensional problems such as image generation, the number of centers is typically much smaller than the dimension $D$.
For example, the DINOv3 ViT-B/16 encoder produces features of dimension $768$, and the MAE-640 encoder of dimension $640$ to $5120$.
In our experiments of Sections~\ref{subsec:exp_image} and~\ref{subsec:exp_cond}, we use $M = 256$ centers for $N_q = N_p = 4096$ samples and $M = 128$ centers for $N_q = N_p = 512$ samples, so that the relative cost $\frac{M}{N}\big(1 + \frac{M}{D}\big)$ is at most $9\%$ and $30\%$, respectively, for these encoders.

\paragraph{Grouping.}
In image generation, a mini-batch is split into $N_g$ independent groups of $N$ generated and $N$ target samples (Section~\ref{subsec:conditional}), so that the costs of all methods are multiplied by $N_g$.
For a fixed total number $N_{\mathrm{tot}} = N_g N$ of generated samples, the drifting field costs $O(N_{\mathrm{tot}} N D)$, which grows linearly with the group size $N$, whereas NKSME costs $O(N_{\mathrm{tot}} M (M + D))$, which, for a fixed number $M$ of centers per group, does not depend on how the mini-batch is split.
Hence NKSME can use larger groups, which reduce the estimation error of the scores, without incurring a higher cost.

\paragraph{Multiple features and temperatures.}
In feature space, the procedure above is applied independently at every spatial location of every feature map (Appendix~\ref{app:implementation}) and for every temperature, so that, with $L$ locations in total and $N_\kappa$ temperatures, the costs of all methods are further multiplied by $L N_\kappa$.
For encoders with many large feature maps, the update directions become a substantial part of a training step, so that the lower cost of NKSME translates into a shorter training step than that of the drifting field with a single group of the same size, as reflected in the measured times of Table~\ref{tab:cifar}.

\begin{table}[t]
\centering
\small
\begin{tabular}{@{}lcc@{}}
\toprule
 & NKSME & \makecell{Drifting /\\KDE plug-in} \\
\midrule
Kernel matrix & $O(MND)$ & $O(N^2 D)$ \\
Divergence term $G$ & $O(MND)$ & -- \\
Gram matrix $K$ & $O(M^2 N)$ & -- \\
Linear solve & $O(M^3 + M^2 D)$ & -- \\
Update direction & $O(MND)$ & $O(N^2 D)$ \\
\midrule
Total time & $O(M^2 N + MND)$ & $O(N^2 D)$ \\
Memory & $O(MN + ND)$ & $O(N^2 + ND)$ \\
\bottomrule
\end{tabular}
\caption{Per-step cost of computing the update directions of one problem with $N$ generated and $N$ data samples in dimension $D$, with $M \leq N$ kernel centers and one temperature.}
\label{tab:complexity}
\end{table}

\section{Identifiability of the Fixed Points}
\label{app:identifiability}

We first ask whether training can stop only at the real distribution $p$, \ie, whether a vanishing estimate of the score difference implies $q = p$.
As in Appendix~\ref{app:complexity}, let $N_q = N_p = N$ be the number of generated samples and of target samples, and let $M$ be the number of kernel centers.
Training uses the empirical estimators $\hat{s}_p$ and $\hat{s}_q$ computed from these samples and centers, which differ from their population versions, obtained as $N, M \to \infty$, by an estimation error that is analyzed in Appendix~\ref{app:spectral}.
In this appendix, we consider the population estimators, which separates the effect of the regularization from that of the sampling.

Throughout Appendices~\ref{app:identifiability} and~\ref{app:spectral}, we make the following regularity assumption, under which integration by parts holds without boundary terms.
Such conditions are standard in score matching and in Stein's method~\cite{hyvarinen2005estimation,sriperumbudur2017density,zhou2020nonparametric}.

\begin{assumption}[regularity]
\label{asm:regularity}
The densities $p$ and $q$ on $\mathbb{R}^D$ are positive and continuously differentiable, with integrable gradients, and $p(x), q(x) = o(\|x\|^{1 - D})$ as $\|x\| \to \infty$.
\end{assumption}

\paragraph{Coefficient functions.}
The estimators $\hat{s}_p$ and $\hat{s}_q$ share the basis functions $h_j(x) = k_\tau(x - c_j)$ of Section~\ref{subsec:training}, where $k_\tau(x) = \exp(-\|x\|^2/\tau)$ is the Gaussian kernel.
Let $\rho$ be the distribution of the kernel centers, which we assume to have a density, \eg, $\rho = \frac{1}{2}(p + q)$ for the centers of Section~\ref{subsec:training}, and let $L^2(\rho)^D$ be the space of coefficient functions $a: \mathbb{R}^D \to \mathbb{R}^D$ with $\|a\|_{L^2(\rho)}^2 = \int \|a(c)\|_2^2\, d\rho(c) < \infty$.
The population counterpart of a linear combination of the basis functions is given by the operator $S_\rho$, which maps $a \in L^2(\rho)^D$ to the vector field
\begin{equation}
\label{eq:coefficient_field}
    (S_\rho a)(x) = \int k_\tau(x - c)\, a(c)\, d\rho(c).
\end{equation}

\paragraph{Population estimators.}
NKSME with the centers $c_1, \dots, c_M$ can be written as $\hat{s}(x) = \frac{1}{M} \sum_j k_\tau(x - c_j)\, a(c_j)$ with the coefficients $a(c_j) = M \theta_j$, where $\theta_j$ is the $j$-th row of $\Theta$, so that its penalty is $\lambda \|\Theta\|_F^2 = \alpha^2\, \frac{1}{M} \sum_j \|a(c_j)\|_2^2$ with $\alpha^2 = \lambda / M$.
Replacing the averages over the centers and over the samples of a distribution $r$ by the expectations under $\rho$ and $r$, NKSME computed from samples of $r$ is an empirical version of the population estimator $s_r^\alpha = S_\rho a_r$, \ie, the vector field~\eqref{eq:coefficient_field} with the coefficient function
\begin{equation}
\label{eq:population_estimator}
\begin{aligned}
    a_r = \operatorname*{arg\,min}_{a \in L^2(\rho)^D} {} & \mathbb{E}_{X \sim r}\big[\|S_\rho a(X)\|_2^2 + 2 \operatorname{div} S_\rho a(X)\big] \\
    & + \alpha^2 \|a\|_{L^2(\rho)}^2.
\end{aligned}
\end{equation}
Since the centers are shared, $s_p^\alpha$ and $s_q^\alpha$ are combinations of the same kernels with the same penalty.

\begin{theorem}[identifiability]
\label{thm:identifiability}
Let $\alpha > 0$. If $s_p^\alpha = s_q^\alpha$, then $p = q$.
\end{theorem}

Theorem~\ref{thm:identifiability} holds for every fixed $\alpha > 0$, not only in the limit $\alpha \to 0$, so that the fixed points of the regularized estimators, and not only those of the exact gradient~\eqref{eq:difference_of_score}, identify the target distribution.

In practice, the update directions are only evaluated at the generated samples, so that training stops when $g_i = \hat{s}_q(x_i) - \hat{s}_p(x_i) = 0$ for $i = 1, \dots, N_q$.
With shared centers, $\hat{s}_p = h \Theta_p$ and $\hat{s}_q = h \Theta_q$, so that these conditions read $H_q (\Theta_q - \Theta_p) = 0$, where $H_q \in \mathbb{R}^{N_q \times M}$ is the matrix of the basis functions at the generated samples.
If $N_q \geq M$, $H_q$ has full column rank for generic sample positions, since the basis functions $h_j$ with distinct centers are linearly independent, so that $\Theta_q = \Theta_p$ and $\hat{s}_q = \hat{s}_p$ on the whole space $\mathbb{R}^D$.
A vanishing update at the generated samples thus already implies equal estimators everywhere, and Theorem~\ref{thm:identifiability} shows that equal estimators identify the target distribution in the population limit.

\subsection{Proof of Theorem~\texorpdfstring{\ref{thm:identifiability}}{\getrefnumber{thm:identifiability}}}
\label{app:identifiability_proof}

Since $k_\tau \leq 1$ and $k_\tau$ has bounded derivatives, the Cauchy--Schwarz inequality shows that every $S_\rho a$ is continuous and bounded with bounded first derivatives.
For $r \in \{p, q\}$, the objective in~\eqref{eq:population_estimator} is a continuous and strictly convex quadratic functional of $a$, so that $a_r$ is characterized by the first-order condition that, for all $b \in L^2(\rho)^D$,
\begin{equation}
\label{eq:first_order}
    \mathbb{E}_{X \sim r}\big[S_\rho b(X) \cdot s_r^\alpha(X) + \operatorname{div} S_\rho b(X)\big] = -\alpha^2 \langle b, a_r \rangle_{L^2(\rho)}.
\end{equation}
Moreover, since the first term of the objective depends on $a$ only through $S_\rho a$, $a_r$ is the coefficient function of $s_r^\alpha$ with the smallest norm, \ie, the orthogonal projection of any coefficient function of $s_r^\alpha$ onto the orthogonal complement of the closed kernel of $S_\rho$.

Let $f = s_p^\alpha = s_q^\alpha$ and $u = p - q$.
Then $a_p = a_q$, so that, subtracting the first-order conditions~\eqref{eq:first_order} for $r = p$ and $r = q$, the penalty terms cancel, and integration by parts gives, for every $b \in L^2(\rho)^D$,
\begin{equation}
\label{eq:vector_measure}
    \int S_\rho b(x) \cdot \big(u(x) f(x) - \nabla u(x)\big)\, dx = 0,
\end{equation}
where the boundary terms vanish because $S_\rho b$ and its derivatives are bounded and $u$ and $\nabla u$ are integrable.
For each $d$, $\nu_d = (u f^d - \partial_d u)\, dx$ is a finite signed measure.
Taking $b$ with a single nonzero component $b^d$ in~\eqref{eq:vector_measure}, Fubini's theorem and the evenness of $k_\tau$ give $\int b^d(c)\, (k_\tau * \nu_d)(c)\, d\rho(c) = 0$ for every $b^d \in L^2(\rho)$.
Since $k_\tau * \nu_d$ is bounded, we may take $b^d = k_\tau * \nu_d$, which gives
\begin{equation*}
    \mathbb{E}_{C \sim \rho}\big[(k_\tau * \nu_d)(C)^2\big] = 0.
\end{equation*}
Hence $k_\tau * \nu_d$ vanishes on a set of full $\rho$-measure, which has positive Lebesgue measure because $\rho$ has a density.
Since $k_\tau$ is Gaussian, $k_\tau * \nu_d$ is real-analytic, and a real-analytic function that vanishes on a set of positive Lebesgue measure vanishes identically.
Taking Fourier transforms, $\hat{k}_\tau \hat{\nu}_d = 0$ with $\hat{k}_\tau > 0$, so that $\nu_d = 0$.
Therefore $\nabla u = u f$ almost everywhere, and everywhere since both sides are continuous.
For $x_0, x \in \mathbb{R}^D$, the function $\phi(t) = u(x_0 + t(x - x_0))$ then satisfies $\phi' = a \phi$ with the continuous coefficient $a(t) = f(x_0 + t(x - x_0)) \cdot (x - x_0)$, so that $\phi(1) = \phi(0) \exp(\int_0^1 a(t)\, dt)$.
Thus $u$ either vanishes identically or vanishes nowhere.
In the latter case, $u$ has a constant sign by continuity, which contradicts $\int u\, dx = 0$.
Hence $u = 0$, \ie, $p = q$.
\hfill$\square$

\section{Convergence Rate of NKSME}
\label{app:spectral}

Appendix~\ref{app:identifiability} shows that the population estimators identify the target distribution at any fixed $\alpha > 0$.
In this appendix, we show that, under stronger assumptions, NKSME computed from $N$ samples of a distribution $r$ converges to the true score of $r$ as $N \to \infty$, where the number $M \leq N$ of kernel centers and the regularization parameter $\lambda$ are chosen depending on $N$, and we derive its convergence rates in $N$.
Throughout, $r \in \{p, q\}$ is one of the distributions of Assumption~\ref{asm:regularity}, with score
\begin{equation}
    s_r(x) = \nabla \log r(x),
\end{equation}
the samples $z_1, \dots, z_N \sim r$ are i.i.d., and the bandwidth $\tau$ and the dimension $D$ are fixed.

\paragraph{Function space and operator.}
We use the RKHS framework of~\cite[Sections 2.1 and 3.1]{zhou2020nonparametric}.
Let $\mathcal{H}_\tau$ be the RKHS of the kernel $(x, y) \mapsto k_\tau(x - y)$, in which point evaluations are reproduced, \ie, $f(x) = \langle f, k_\tau(\cdot - x) \rangle_{\mathcal{H}_\tau}$, and let $\mathcal{H}_\tau^D$ be the space of vector fields $f = (f^1, \dots, f^D)$ with $f^d \in \mathcal{H}_\tau$, equipped with the inner product $\langle f, f' \rangle = \sum_d \langle f^d, f'^d \rangle_{\mathcal{H}_\tau}$.
We define the operator $T$ on $\mathcal{H}_\tau^D$ by
\begin{equation*}
    T f = \mathbb{E}_{X \sim r}\big[k_\tau(\cdot - X) f(X)\big],
\end{equation*}
which is self-adjoint and positive semi-definite, with norm at most $k_\tau(0) = 1$.

\paragraph{Source condition.}
The smoothness of the score is measured by a source condition.
Since $T$ is compact, self-adjoint and positive semi-definite, it has an eigendecomposition $T = \sum_i \mu_i \langle e_i, \cdot \rangle\, e_i$ with $\mu_i \geq 0$ and orthonormal $e_i \in \mathcal{H}_\tau^D$, through which functions of $T$ are defined, \eg, $T^\nu = \sum_i \mu_i^\nu \langle e_i, \cdot \rangle\, e_i$ for $\nu \geq 0$.
The source condition $s_r = T^\nu f_r$ with $f_r \in \mathcal{H}_\tau^D$ means that $\langle s_r, e_i \rangle = \mu_i^\nu \langle f_r, e_i \rangle$ for all $i$.
For $\nu = 0$, the source condition only requires $s_r \in \mathcal{H}_\tau^D$, and a larger $\nu$ requires the components of $s_r$ along the eigenfunctions with small eigenvalues to be smaller, \ie, a score that is smoother relative to $r$ and $k_\tau$.
In particular, for $\nu' \leq \nu$, the source condition with $\nu$ implies that with $\nu'$, since $T^\nu f_r = T^{\nu'} (T^{\nu - \nu'} f_r)$ with $T^{\nu - \nu'} f_r \in \mathcal{H}_\tau^D$ and $\|T\| \leq 1$.

\begin{assumption}[source condition]
\label{asm:source}
For $r \in \{p, q\}$, the score satisfies $s_r = T^\nu f_r$ for some $f_r \in \mathcal{H}_\tau^D$ and $\nu \geq 0$, where $T$ is defined with $r$.
\end{assumption}

Source conditions are the standard way to quantify the smoothness of the target in the analysis of regularized kernel methods and inverse problems~\cite{engl1996regularization,smale2007learning,caponnetto2007optimal,bauer2007regularization,rudi2017generalization}, and they underlie the rates of kernel score estimators~\cite{sriperumbudur2017density,zhou2020nonparametric}.
For the Gaussian kernel, however, Assumption~\ref{asm:source} is restrictive, since the functions of $\mathcal{H}_\tau$ are smooth and vanish at infinity, whereas, \eg, the score of a Gaussian distribution grows linearly.
It is thus appropriate only on a bounded region containing the samples, and the rates below should be read as describing the behavior of NKSME in that region rather than as predictions for finite samples, as discussed in the scope of the analysis below.

\paragraph{Full basis.}
For the full basis, the kernel centers of NKSME in Section~\ref{subsec:kernel_score_matching} are all the samples, \ie,
\begin{equation}
\label{eq:centers_full}
    M = N, \quad c_j = z_j, \quad j = 1, \dots, N.
\end{equation}
This is the case of $\hat{s}_q$ and $\hat{s}_p$ when the kernels are centered at all generated samples and at all target samples, respectively.

\begin{theorem}[full basis]
\label{thm:full}
Let $\hat{s}$ be NKSME with the centers~\eqref{eq:centers_full}.
Under Assumptions~\ref{asm:regularity} and~\ref{asm:source} with $\nu \in [0, 2]$,
choosing $\lambda = N^{\nu / (\nu + 1)}$, NKSME satisfies
\begin{equation*}
\begin{aligned}
    \sup_{x \in \mathbb{R}^D} \|\hat{s}(x) - s_r(x)\|_2 &= O_p\big(N^{-\frac{\nu}{2\nu + 2}}\big), \\
    \|\hat{s} - s_r\|_{L^2(r)} &= O_p\big(N^{-\frac{\nu + 1/2}{2\nu + 2}}\big), \quad \nu \leq \tfrac{3}{2}.
\end{aligned}
\end{equation*}
\end{theorem}

The $L^2(r)$ rate of NKSME reaches $O_p(N^{-2/5})$ at $\nu = 3/2$, whereas the rates of the Stein gradient estimator~\cite{li2018gradient} and of the kernel exponential family estimator~\cite{sriperumbudur2017density} saturate at $O_p(N^{-1/3})$~\cite[Remarks 4.3 and 4.5]{zhou2020nonparametric}.
Unlike the bound in $L^2(r)$, which controls the error only where $r$ has mass, the uniform bound controls it at every point of $\mathbb{R}^D$, including points away from the samples.
Both rates saturate, \ie, they no longer improve for smoother scores, at $\nu = 2$ and $\nu = \frac{3}{2}$, respectively, because of the regularization (Appendix~\ref{app:spectral_proof}).
Since Assumption~\ref{asm:source} with a larger $\nu$ implies it with a smaller one, the rates of the saturation points apply to smoother scores.

The full basis, however, requires forming and solving $N \times N$ linear systems, whose cost grows as $O(N^3)$ (Appendix~\ref{app:complexity}).
To improve the efficiency, Section~\ref{subsec:training} uses $M \leq \min(N_p, N_q)$ kernel centers drawn at random, and in some cases $M \ll \min(N_p, N_q)$, so that the linear systems are only of size $M \times M$.
The following results show that such a random basis retains the convergence of NKSME.

\paragraph{Random basis.}
In the setting of Section~\ref{subsec:training}, the $M$ kernel centers differ from the samples in general, and $h_j(x) = k_\tau(x - c_j)$.
We first consider centers drawn from the distribution $r$ of the samples, independently of the samples, \ie,
\begin{equation}
\label{eq:centers_same}
    c_1, \dots, c_M \sim r \text{ i.i.d.}, \quad \text{independent of } z_1, \dots, z_N.
\end{equation}
This is the case of $\hat{s}_p$ with centers drawn among target samples only and, symmetrically, of $\hat{s}_q$ with centers drawn among generated samples only, if the samples that serve as centers are not used in $K$ and $G$.
The independence is a simplification of Section~\ref{subsec:training}, where the centers are drawn among the samples themselves, as discussed in the scope of the analysis below.

\begin{theorem}[random basis]
\label{thm:random}
Under Assumptions~\ref{asm:regularity} and~\ref{asm:source} with $\nu \in [\frac{1}{2}, \frac{3}{2}]$,
choosing $\lambda = M N^{-1/(\nu + 1)}$ and $c_0 N^{(2\nu + 1)/(2\nu + 2)} \log N \leq M \leq N$ for a large enough constant $c_0$, NKSME with the centers~\eqref{eq:centers_same} satisfies
\begin{equation*}
    \|\hat{s} - s_r\|_{L^2(r)} = O_p\big(N^{-\frac{\nu + 1/2}{2\nu + 2}}\big).
\end{equation*}
\end{theorem}

Theorem~\ref{thm:random} attains the $L^2(r)$ rate of Theorem~\ref{thm:full} with $M \ll N$ centers instead of $N$, and with $\lambda = M N^{-1/(\nu + 1)}$ instead of $N^{\nu/(\nu + 1)}$, \eg, $M \gtrsim N^{2/3} \log N$ for $\nu = \frac{1}{2}$.
As in Theorem~\ref{thm:full}, the rate saturates at $\nu = \frac{3}{2}$, where it is $O_p(N^{-2/5})$.
For kernel exponential families, which model the log-density, convergence rates of score matching with a random subset of the samples as basis were obtained in~\cite{sutherland2018efficient}, whereas NKSME models the score directly with random kernel centers.

\paragraph{Mixed basis.}
The centers of Section~\ref{subsec:training}, half of which are drawn among the generated samples and half among the target samples, follow the mixture $\rho = \frac{1}{2}(p + q)$, which is shared by $\hat{s}_p$ and $\hat{s}_q$.
As for the random basis, we consider centers drawn independently of the samples, \ie,
\begin{equation}
\label{eq:centers_mixed}
    c_1, \dots, c_M \sim \rho \text{ i.i.d.}, \quad \text{independent of the samples},
\end{equation}
which simplifies Section~\ref{subsec:training} as discussed in the scope of the analysis below.

\begin{theorem}[mixed basis]
\label{thm:mixed}
Under Assumptions~\ref{asm:regularity} and~\ref{asm:source} with $\nu \geq \frac{1}{2}$,
choosing $\lambda = M N^{-1/2}$ and $c_0 \sqrt{N} \log N \leq M \leq N$ for a large enough constant $c_0$, NKSME with the centers~\eqref{eq:centers_mixed} satisfies
\begin{equation*}
    \|\hat{s}_r - s_r\|_{L^2(r)} = O_p\big(N^{-1/4}\big), \quad r \in \{p, q\}.
\end{equation*}
\end{theorem}

Theorem~\ref{thm:mixed} is the only case in which convergence rates hold for both score estimators at once, and it holds whatever the overlap of $p$ and $q$, because the distribution $\rho = \frac{1}{2}(p + q)$ of the centers satisfies $\rho \geq \frac{1}{2} r$ for both $r = p$ and $r = q$, so that the centers cover the regions of both distributions.
With centers drawn from one distribution only, Theorem~\ref{thm:random} bounds only one of the estimators, \eg, $\hat{s}_p$ with centers drawn among target samples, whereas the other one, $\hat{s}_q$, is left without a bound, since $p$ does not dominate $q$ and $\hat{s}_q$ is biased toward zero where $p$ puts little mass, as in the early stage of training.
Since the update direction requires both estimators, this motivates the mixed centers of Section~\ref{subsec:training}.
The price is a slower rate than that of Theorem~\ref{thm:random}, since only the smoothness $\nu = \frac{1}{2}$ transfers from $T$ to the operator that governs the random basis, which depends on both $\rho$ and $r$ (Appendix~\ref{app:random_basis}).

Since both estimators converge, so does the estimated score difference that drives the training.

\begin{corollary}[score difference]
\label{cor:difference}
Under the assumptions of Theorem~\ref{thm:mixed}, assume moreover that $q(x) \leq B\, p(x)$ for all $x$ and a constant $B \geq 1$.
Then
\begin{equation*}
    \big\|(\hat{s}_q - \hat{s}_p) - (s_q - s_p)\big\|_{L^2(q)} = O_p\big(N^{-1/4}\big).
\end{equation*}
\end{corollary}

\noindent\emph{Proof.}
By the triangle inequality and $\|f\|_{L^2(q)} \leq \sqrt{B}\, \|f\|_{L^2(p)}$, the left-hand side is at most $\|\hat{s}_q - s_q\|_{L^2(q)} + \sqrt{B}\, \|\hat{s}_p - s_p\|_{L^2(p)}$, and Theorem~\ref{thm:mixed} bounds both terms.
\hfill$\square$

The norm in $L^2(q)$ measures the error of the update directions at the generated samples.
The condition $q \leq B\, p$ excludes generated samples in regions where the target density is small compared with $q$, as in the early stage of training, where the error of $\hat{s}_p$ at the generated samples is not controlled by Theorem~\ref{thm:mixed}.

\paragraph{Scope of the analysis.}
These results concern the estimation of the score of a fixed distribution from $N$ i.i.d.\ samples, and their scope is limited as follows.
First, Theorems~\ref{thm:random} and~\ref{thm:mixed} assume that the centers are drawn independently of the samples, whereas part of the centers of Section~\ref{subsec:training} are drawn among the samples themselves, and they bound the error in $L^2(r)$ only.
Removing the independence assumption requires controlling the dependence between the centers and the samples, which we leave to future work.
Second, Assumption~\ref{asm:source} may not be realistic for the distributions of generated and real images or their features beyond a bounded region, as discussed above, and so may the resulting rates, which are asymptotic.
Third, the rates are for a fixed dimension $D$, whose dependence enters only through the constants, and do not cover the high-dimensional regime of our experiments, where $D$ is comparable to $N$.
Likewise, the bandwidth $\tau$ is fixed in the analysis, whereas Section~\ref{subsec:training} computes it from the current mini-batches, so that it depends on the samples and changes during training.
Finally, $\nu$ is unknown in practice, so that the choices of $\lambda$ in Theorems~\ref{thm:full} to~\ref{thm:mixed} cannot be applied, and we use the practical choice of $\lambda$ in Section~\ref{subsec:training} instead.

\subsection{Proof of Theorem~\texorpdfstring{\ref{thm:full}}{\getrefnumber{thm:full}}}
\label{app:spectral_proof}

The proof represents NKSME as a spectral regularization estimator (Lemma~\ref{lem:full}) and applies the convergence analysis of~\cite{zhou2020nonparametric} (Lemma~\ref{lem:zhou}).

\paragraph{Empirical operator.}
We use the empirical operator $T_N$ on $\mathcal{H}_\tau^D$ and the element $\zeta_N \in \mathcal{H}_\tau^D$ of~\cite[Section 3.1]{zhou2020nonparametric} (denoted therein by $\hat{L}_K$ and $\hat{\zeta}$),
\begin{align}
    T_N f &= \frac{1}{N} \sum_{k=1}^N k_\tau(\cdot - z_k)\, f(z_k), \label{eq:TN} \\
    \zeta_N &= \frac{1}{N} \sum_{k=1}^N \nabla k_\tau(z_k - \cdot), \label{eq:zetaN}
\end{align}
where $\nabla k_\tau$ is the gradient of $k_\tau$.
Like $T$, the operator $T_N$ is self-adjoint and positive semi-definite, with norm at most $1$, and functions of $T_N$ are defined through its eigendecomposition as for $T$.
For the centers~\eqref{eq:centers_full}, $h_k = k_\tau(\cdot - z_k)$, and the definitions of $H$ and $G$ in Section~\ref{subsec:kernel_score_matching} give
\begin{equation}
\label{eq:TN_full}
    T_N h = h \big(\tfrac{1}{N} H\big), \qquad T_N \zeta_N = h \big(\tfrac{1}{N} G^T\big),
\end{equation}
where $T_N$ acts on the row $h = (h_1, \dots, h_N)$ componentwise.

\begin{lemma}[NKSME with finitely many samples and full basis]
\label{lem:full}
Let $g_\alpha(\mu) = \mu / (\mu^2 + \alpha^2)$ with $\alpha = \sqrt{\lambda / N}$.
Then $\hat{s} = -g_\alpha(T_N)\, \zeta_N$ on the whole space $\mathbb{R}^D$.
\end{lemma}

\noindent\emph{Proof.}
By~\eqref{eq:TN_full}, $(T_N^2 + \alpha^2)^{-1}$ acts on the coefficients in the basis $h$ as the matrix $(\frac{1}{N^2} H^2 + \alpha^2 I)^{-1}$.
Since $g_\alpha(T_N) = (T_N^2 + \alpha^2)^{-1} T_N$, $K = \frac{1}{N} H^2$ and $N \alpha^2 = \lambda$, we obtain with~\eqref{eq:solution}
\begin{equation*}
\begin{aligned}
    g_\alpha(T_N)\, \zeta_N &= h \big(\tfrac{1}{N^2} H^2 + \alpha^2 I\big)^{-1} \tfrac{1}{N} G^T \\
    &= h (K + \lambda I)^{-1} G^T = -h \Theta^* = -\hat{s}.
\end{aligned}
\end{equation*}
\hfill$\square$

Lemma~\ref{lem:full} shows that NKSME is the spectral regularization estimator $\hat{s}_g = -g_\alpha(T_N)\, \zeta_N$ of~\cite[Eq.~(8)]{zhou2020nonparametric} with the Gaussian kernel and the filter $g_\alpha$.

The convergence analysis of spectral regularization score estimators is the technical part, and we take it from~\cite{zhou2020nonparametric}.
Following~\cite[Definition 4.1]{zhou2020nonparametric}, a family of filters $g_\alpha: [0, \infty) \to \mathbb{R}$, $\alpha > 0$, is a regularizer with qualification $\bar{\nu}$ if
\begin{itemize}
    \item $|\mu\, g_\alpha(\mu)|$, $\alpha\, |g_\alpha(\mu)|$ and $|1 - \mu\, g_\alpha(\mu)|$ are bounded uniformly in $0 < \mu \leq D$ and $0 < \alpha \leq D$, and
    \item $\bar{\nu}$ is the largest exponent such that $\sup_{0 < \mu \leq D} |1 - \mu\, g_\alpha(\mu)|\, \mu^{\bar{\nu}} \leq c\, \alpha^{\bar{\nu}}$ with $c$ independent of $\alpha$.
\end{itemize}

\begin{lemma}[{\cite[Theorem 4.2]{zhou2020nonparametric}}]
\label{lem:zhou}
Let $g_\alpha$ be a regularizer with qualification $\bar{\nu}$.
Under Assumptions~\ref{asm:regularity} and~\ref{asm:source} with $\nu \in [0, \bar{\nu}]$, the estimator $\hat{s}_g = -g_\alpha(T_N)\, \zeta_N$ with $\alpha = N^{-1/(2\nu + 2)}$ satisfies
\begin{equation*}
\begin{aligned}
    \|\hat{s}_g - s_r\|_{\mathcal{H}_\tau^D} &= O_p\big(N^{-\frac{\nu}{2\nu + 2}}\big), \\
    \|\hat{s}_g - s_r\|_{L^2(r)} &= O_p\big(N^{-\frac{\nu + 1/2}{2\nu + 2}}\big), \quad \nu \leq \bar{\nu} - \tfrac{1}{2}.
\end{aligned}
\end{equation*}
\end{lemma}

The assumptions of~\cite{zhou2020nonparametric} hold here: Assumptions B.1--B.3 follow from Assumption~\ref{asm:regularity}, Assumption B.4 holds since $\|\nabla k_\tau(x - \cdot)\|^2 = \sum_d \frac{\partial^2}{\partial x^d \partial y^d} k_\tau(x - y)\big|_{y = x} = 2D/\tau$ for all $x$, and Assumption B.5 holds with $\kappa^2 = D$.

\paragraph{Proof of Theorem~\ref{thm:full}.}
We now combine Lemmas~\ref{lem:full} and~\ref{lem:zhou}.
By Lemma~\ref{lem:full}, NKSME is the spectral estimator with the filter $g_\alpha(\mu) = \mu / (\mu^2 + \alpha^2)$.
Since $\mu^2 \leq \mu^2 + \alpha^2$, $2 \alpha \mu \leq \mu^2 + \alpha^2$ and $1 - \mu\, g_\alpha(\mu) = \alpha^2 / (\mu^2 + \alpha^2) \in (0, 1]$, we have $\mu\, g_\alpha(\mu) \leq 1$, $\alpha\, g_\alpha(\mu) \leq \frac{1}{2}$ and $|1 - \mu\, g_\alpha(\mu)| \leq 1$, so that $g_\alpha$ is a regularizer in the sense of Lemma~\ref{lem:zhou}.
Substituting $\mu = t \alpha$ gives $|1 - \mu\, g_\alpha(\mu)|\, \mu^\nu = \alpha^\nu\, t^\nu / (1 + t^2) \leq \alpha^\nu$ for $\nu \in [0, 2]$, whereas for $\nu > 2$ and $\mu = D$ it equals $\alpha^2 D^\nu / (D^2 + \alpha^2)$, which is not $O(\alpha^\nu)$ as $\alpha \to 0$, so that $g_\alpha$ has qualification $\bar{\nu} = 2$.
Hence Lemma~\ref{lem:zhou} applies to NKSME with $\bar{\nu} = 2$ and $\alpha = \sqrt{\lambda/N} = N^{-1/(2\nu + 2)}$, which gives the rate in $L^2(r)$ and the rate $O_p(N^{-\nu/(2\nu + 2)})$ in $\mathcal{H}_\tau^D$.
Finally, for every $f \in \mathcal{H}_\tau^D$ and $x \in \mathbb{R}^D$, the reproducing property and the Cauchy--Schwarz inequality give $\|f(x)\|_2^2 = \sum_d \langle f^d, k_\tau(\cdot - x) \rangle^2 \leq k_\tau(0) \|f\|^2 = \|f\|^2$, so the rate in $\mathcal{H}_\tau^D$ also holds uniformly on $\mathbb{R}^D$.
\hfill$\square$

\subsection{Preparations for the Proofs of Theorems~\texorpdfstring{\ref{thm:random}}{\getrefnumber{thm:random}} and~\texorpdfstring{\ref{thm:mixed}}{\getrefnumber{thm:mixed}}}
\label{app:random_basis}

We recall the setting of Section~\ref{subsec:kernel_score_matching}: NKSME is computed from the samples $z_1, \dots, z_N \sim r$ with the kernel centers $c_1, \dots, c_M$, which are arbitrary in Lemma~\ref{lem:separate} below and drawn at random afterward.
Our proofs follow the analysis of random features for kernel ridge regression~\cite{rudi2017generalization}, see also~\cite{rudi2015less} for the Nystr\"om method, adapted to score matching through Lemma~\ref{lem:smoothed} below.

\paragraph{Empirical operator with a random basis.}
Like $T_N$ in~\eqref{eq:TN}, we define the empirical operator of the centers on $\mathcal{H}_\tau^D$ by
\begin{equation}
\label{eq:CM}
    C_M f = \frac{1}{M} \sum_{j=1}^M k_\tau(\cdot - c_j)\, f(c_j).
\end{equation}
With the basis functions $h_j = k_\tau(\cdot - c_j)$, \eqref{eq:TN}, \eqref{eq:zetaN} and~\eqref{eq:CM} and the definitions of $H$, $K$ and $G$ in Section~\ref{subsec:kernel_score_matching} give
\begin{equation}
\label{eq:CM_basis}
    C_M T_N h = h \big(\tfrac{1}{M} K\big), \qquad C_M \zeta_N = h \big(\tfrac{1}{M} G^T\big),
\end{equation}
which is consistent with~\eqref{eq:TN_full} for the full basis, where $C_M = T_N$ and $K = \frac{1}{N} H^2$.

\begin{lemma}[NKSME with finitely many samples and separate centers]
\label{lem:separate}
Let $\alpha = \sqrt{\lambda / M}$.
Then
\begin{equation*}
    \hat{s} = -C_M^{1/2} \big(C_M^{1/2} T_N C_M^{1/2} + \alpha^2\big)^{-1} C_M^{1/2}\, \zeta_N
\end{equation*}
on the whole space $\mathbb{R}^D$.
If $M = N$ and $c_j = z_j$ for all $j$, then $C_M = T_N$ and this reduces to Lemma~\ref{lem:full}.
\end{lemma}

\noindent\emph{Proof.}
We proceed as for Lemma~\ref{lem:full}, with $C_M T_N$ in place of $T_N^2$.
Since $(C_M T_N + \alpha^2)\, C_M^{1/2} = C_M^{1/2} (C_M^{1/2} T_N C_M^{1/2} + \alpha^2)$ and the spectrum of $C_M T_N$ lies in $[0, \infty)$, the right-hand side of the claim equals $-(C_M T_N + \alpha^2)^{-1} C_M \zeta_N$.
By~\eqref{eq:CM_basis}, $(C_M T_N + \alpha^2)^{-1}$ acts on the coefficients in the basis $h$ as the matrix $(\frac{1}{M} K + \alpha^2 I)^{-1}$, so that, with $M \alpha^2 = \lambda$ and~\eqref{eq:solution}, this equals
\begin{equation*}
\begin{aligned}
    & -h \big(\tfrac{1}{M} K + \alpha^2 I\big)^{-1} \tfrac{1}{M} G^T \\
    & = -h (K + \lambda I)^{-1} G^T = h \Theta^* = \hat{s}.
\end{aligned}
\end{equation*}
\hfill$\square$

\paragraph{Population operators.}
For centers drawn from a distribution $\rho$, we define the operator $C$ on $\mathcal{H}_\tau^D$ by
\begin{equation}
\label{eq:Cpop}
    C f = \mathbb{E}_{Y \sim \rho}\big[k_\tau(\cdot - Y)\, f(Y)\big],
\end{equation}
which is the population counterpart of $C_M$ in~\eqref{eq:CM}, as $T$ is that of $T_N$ in~\eqref{eq:TN}.
As $N, M \to \infty$, the operators $T_N$ and $C_M$ and the element $\zeta_N$ converge to $T$, $C$ and the population counterpart of $\zeta_N$ in~\eqref{eq:zetaN},
\begin{equation}
\label{eq:zeta}
    \zeta = \mathbb{E}_{X \sim r}\big[\nabla k_\tau(X - \cdot)\big].
\end{equation}
Since $k_\tau$ is smooth, partial derivatives are also reproduced in $\mathcal{H}_\tau$, so that $\langle f, \nabla k_\tau(x - \cdot) \rangle = \operatorname{div} f(x)$ and hence
\begin{equation}
\label{eq:div_zeta}
    \mathbb{E}_{X \sim r}[\operatorname{div} f(X)] = \langle f, \zeta \rangle, \quad f \in \mathcal{H}_\tau^D.
\end{equation}
Moreover, since $s_r\, r = \nabla r$, integration by parts, whose boundary terms vanish under Assumption~\ref{asm:regularity}, gives the Stein identity $\mathbb{E}_{X \sim r}[\operatorname{div} f(X)] = -\mathbb{E}_{X \sim r}[f(X) \cdot s_r(X)]$, so that
\begin{equation}
\label{eq:stein}
\begin{aligned}
    & \mathbb{E}_{X \sim r}\big[\|f(X)\|_2^2 + 2 \operatorname{div} f(X)\big] \\
    & = \|f - s_r\|_{L^2(r)}^2 - \|s_r\|_{L^2(r)}^2
\end{aligned}
\end{equation}
for every bounded vector field $f$ with bounded first derivatives, \ie, the population score matching objective is the squared $L^2(r)$ distance to the true score up to a constant.

\paragraph{Synthesis operators.}
The operator $S_\rho$ in~\eqref{eq:coefficient_field} synthesizes a vector field from a coefficient function.
In the same way, we define the synthesis operator $S_r$ on the space $L^2(r)^D$ of square-integrable vector fields, with the norm $\|\cdot\|_{L^2(r)}$, by
\begin{equation}
\label{eq:Sr}
    S_r g = \mathbb{E}_{X \sim r}\big[k_\tau(\cdot - X)\, g(X)\big], \quad g \in L^2(r)^D.
\end{equation}
By the reproducing property, $\langle S_r g, f \rangle = \mathbb{E}_{X \sim r}[g(X) \cdot f(X)]$ for $f \in \mathcal{H}_\tau^D$, so that the adjoint $S_r^*$ is the inclusion of $\mathcal{H}_\tau^D$ into $L^2(r)^D$, $S_r S_r^* f = \mathbb{E}_{X \sim r}[k_\tau(\cdot - X)\, f(X)]$, and $\mathbb{E}_{X \sim r}[\|f(X)\|_2^2] = \|S_r^* f\|_{L^2(r)}^2$.
Similarly, viewing $S_\rho$ as an operator from $L^2(\rho)^D$ into $\mathcal{H}_\tau^D$, its adjoint $S_\rho^*$ restricts $f \in \mathcal{H}_\tau^D$ to an element of $L^2(\rho)^D$.
The same holds for the synthesis operator $S_M = S_{\rho_M}$ of the empirical distribution $\rho_M = \frac{1}{M} \sum_j \delta_{c_j}$ of the centers, \ie, $S_M a = \frac{1}{M} \sum_j k_\tau(\cdot - c_j)\, a(c_j)$.
Hence, by the definitions of $T$, \eqref{eq:Cpop} and~\eqref{eq:CM},
\begin{equation}
\label{eq:factorization}
    T = S_r S_r^*, \quad C = S_\rho S_\rho^*, \quad C_M = S_M S_M^*,
\end{equation}
and $\mathbb{E}_{X \sim r}[\|f(X)\|_2^2] = \langle f, T f \rangle$.

\paragraph{Estimators with infinitely many samples.}
We compare NKSME with two estimators computed from infinitely many samples of $r$, both with $\alpha^2 = \lambda / M$.
The first is the population estimator $s_r^\alpha$ of~\eqref{eq:population_estimator}, with the distribution $\rho$ of the centers.
The second, between NKSME and $s_r^\alpha$, keeps the given centers, \ie, it is the estimator~\eqref{eq:population_estimator} with $\rho$ replaced by $\rho_M$, which we denote by $s_M^\alpha = S_M a_M$ with the corresponding minimizer $a_M$.

\begin{lemma}[NKSME with infinitely many samples and separate centers]
\label{lem:infinite}
With $A_M = C_M^{1/2} T C_M^{1/2}$,
\begin{equation}
\label{eq:sM_operator}
    s_M^\alpha = -C_M^{1/2} (A_M + \alpha^2)^{-1} C_M^{1/2}\, \zeta.
\end{equation}
\end{lemma}

\noindent\emph{Proof.}
Since $\mathbb{E}_{X \sim r}[\|f(X)\|_2^2] = \langle f, T f \rangle$ and, by~\eqref{eq:div_zeta}, $\mathbb{E}_{X \sim r}[\operatorname{div} f(X)] = \langle f, \zeta \rangle$, the objective of $s_M^\alpha$ equals $\langle a, S_M^* T S_M a \rangle + 2 \langle a, S_M^* \zeta \rangle + \alpha^2 \|a\|^2$, with the norm of $L^2(\rho_M)^D$.
Its minimizer is $a_M = -(S_M^* T S_M + \alpha^2)^{-1} S_M^* \zeta$, so that
\begin{equation*}
    s_M^\alpha = S_M a_M = -S_M (S_M^* T S_M + \alpha^2)^{-1} S_M^* \zeta.
\end{equation*}
As in the proof of Lemma~\ref{lem:separate}, $(C_M T + \alpha^2)\, S_M = S_M (S_M^* T S_M + \alpha^2)$ and $(C_M T + \alpha^2)\, C_M^{1/2} = C_M^{1/2} (A_M + \alpha^2)$, where $C_M T + \alpha^2$ is invertible since the spectrum of $C_M T$ lies in $[0, \infty)$.
Hence both $s_M^\alpha$ and the right-hand side of~\eqref{eq:sM_operator} equal $-(C_M T + \alpha^2)^{-1} C_M\, \zeta$.
\hfill$\square$

The same proof with $\rho$ in place of $\rho_M$ shows that the population estimator satisfies $s_r^\alpha = -C^{1/2} (A + \alpha^2)^{-1} C^{1/2} \zeta$ with $A = C^{1/2} T C^{1/2}$, which is analogous to Lemmas~\ref{lem:separate} and~\ref{lem:infinite} but is not used below.

\paragraph{Smoothing operators on $L^2(r)^D$.}
Let $L = S_r^* C S_r$ and $L_M = S_r^* C_M S_r$, which are the integral operators on $L^2(r)^D$ of the kernels
\begin{equation*}
    \mathbb{E}_{Y \sim \rho}[k_\tau(x - Y)\, k_\tau(Y - y)], \quad \frac{1}{M} \sum_j k_\tau(x - c_j)\, k_\tau(c_j - y),
\end{equation*}
respectively, with norms at most $1$.
These kernels connect two points $x$ and $y$ through the kernel centers, so that $L$ and $L_M$ smooth a vector field by averaging it over the points that share kernel centers with $x$.
The following lemma shows that $s_r^\alpha$ and $s_M^\alpha$ are such smoothings of the true score.
Below, we identify $f \in \mathcal{H}_\tau^D$ with $S_r^* f$.

\begin{lemma}[estimators as smoothed scores]
\label{lem:smoothed}
Assume that $s_r \in L^2(r)^D$. Then
\begin{equation}
\label{eq:L_representation}
\begin{aligned}
    s_r^\alpha &= (L + \alpha^2)^{-1} L\, s_r, \\
    s_M^\alpha &= (L_M + \alpha^2)^{-1} L_M\, s_r.
\end{aligned}
\end{equation}
\end{lemma}

\noindent\emph{Proof.}
Let $R = S_r^* S_\rho$, so that $R a$ is $S_\rho a$ viewed as an element of $L^2(r)^D$.
By~\eqref{eq:stein} with $f = S_\rho a$, the objective in~\eqref{eq:population_estimator} satisfies
\begin{equation}
\label{eq:regularized_objective}
\begin{aligned}
    & \mathbb{E}_{X \sim r}\big[\|S_\rho a(X)\|_2^2 + 2 \operatorname{div} S_\rho a(X)\big] + \alpha^2 \|a\|_{L^2(\rho)}^2 \\
    & = \|R a - s_r\|_{L^2(r)}^2 + \alpha^2 \|a\|_{L^2(\rho)}^2 - \|s_r\|_{L^2(r)}^2,
\end{aligned}
\end{equation}
so that $a_r$ minimizes $\|R a - s_r\|_{L^2(r)}^2 + \alpha^2 \|a\|_{L^2(\rho)}^2$, \ie, $S_\rho a_r$ is the regularized least-squares approximation of $s_r$ by the vector fields $S_\rho a$.
Hence $a_r = (R^* R + \alpha^2)^{-1} R^* s_r$ and $s_r^\alpha = R a_r = (R R^* + \alpha^2)^{-1} R R^* s_r$, where $R R^* = S_r^* S_\rho S_\rho^* S_r = L$ by~\eqref{eq:factorization}.
The same argument with~\eqref{eq:regularized_objective} for $\rho_M$ in place of $\rho$ gives the representation of $s_M^\alpha$.
\hfill$\square$

\paragraph{Error decomposition.}
The error of NKSME splits into the sample error, due to the finitely many samples, the random-feature error, due to the finitely many random centers, and the bias, due to the regularization,
\begin{equation}
\label{eq:error_decomposition}
    \hat{s} - s_r = (\hat{s} - s_M^\alpha) + (s_M^\alpha - s_r^\alpha) + (s_r^\alpha - s_r).
\end{equation}
The sample error is bounded with the representations of Lemmas~\ref{lem:separate} and~\ref{lem:infinite}, and the other two terms with Lemma~\ref{lem:smoothed}.

With the choices of $\lambda$ and $M$ in Theorems~\ref{thm:random} and~\ref{thm:mixed}, the three terms of~\eqref{eq:error_decomposition} are of the same order.
The regularization parameter $\alpha^2 = \lambda / M$ balances the bias against the sample error, and the lower bound on $M$ is exactly what makes the random-feature error no larger than the other two, while also ensuring the concentration of the random features.
Hence the rates are set by the trade-off between bias and sample error, and the random-feature error is controlled by taking enough centers.
This is the trade-off described after the eigenvalue decomposition~\eqref{eq:solution_eig} in Section~\ref{subsec:kernel_score_matching}, where the regularization damps the components poorly determined by the samples, and the centers only need to resolve the remaining ones, which is why $M \ll N$ suffices, as in Section~\ref{subsec:training}.

\subsection{Proof of Theorem~\texorpdfstring{\ref{thm:random}}{\getrefnumber{thm:random}}}
\label{app:proof_d3}

Here $\rho = r$, so that $C = T$, $A = T^2$ and $L = S_r^* T S_r = L_\tau^2$, where $L_\tau = S_r^* S_r$ is the integral operator of $k_\tau$ on $L^2(r)^D$, whose trace is $\mathbb{E}_{X \sim r}[\operatorname{tr} k_\tau(0) I_D] = D$.
Since $S_r^* T^\nu = L_\tau^\nu S_r^*$ and $S_r^* = L_\tau^{1/2} U'$ for a partial isometry $U'$, Assumption~\ref{asm:source} gives
\begin{equation*}
    s_r = L_\tau^{\nu + 1/2} U' f_r = L^\theta g, \quad \|g\| \leq \|f_r\|,
\end{equation*}
with $\theta = \frac{1}{2}(\nu + \frac{1}{2}) \in [\frac{1}{2}, 1]$.
We bound the three terms of~\eqref{eq:error_decomposition} in $L^2(r)$, each with probability at least $1 - \delta$, where $c$ denotes constants that do not depend on $N$, $M$, $\alpha$ and $\delta$.
The bounds on the bias and on the random-feature error use only $s_r = L^\theta g$ with $\theta \in [\frac{1}{2}, 1]$, and not $\rho = r$.

\paragraph{Bias.}
Since $\alpha^2 \mu^\theta / (\mu + \alpha^2) \leq \alpha^{2\theta}$ for $\mu \geq 0$ and $\theta \leq 1$, \eqref{eq:L_representation} gives
\begin{equation}
\label{eq:bias_bound}
    \|s_r^\alpha - s_r\|_{L^2(r)} = \alpha^2 \big\|(L + \alpha^2)^{-1} L^\theta g\big\| \leq \alpha^{2\theta} \|g\|.
\end{equation}

\paragraph{Random-feature error.}
Since $(L + \alpha^2)^{-1} L = I - \alpha^2 (L + \alpha^2)^{-1}$, and similarly for $L_M$, \eqref{eq:L_representation} gives
\begin{equation*}
    s_M^\alpha - s_r^\alpha = \alpha^2 (L_M + \alpha^2)^{-1} (L_M - L) (L + \alpha^2)^{-1} L^\theta g.
\end{equation*}
Here, $L_M - L = \frac{1}{M} \sum_j (\phi_{c_j} \otimes \phi_{c_j} - L)$ with $\phi_c = k_\tau(\cdot - c)$ and $\phi_c \otimes \phi_c$ acting componentwise on vector fields, is an average of i.i.d.\ centered self-adjoint operators, and $\|(L + \alpha^2)^{-1/2} \phi_c\|^2 \leq 1/\alpha^2$.
The Bernstein inequality for self-adjoint operators~\cite{minsker2017some}, applied as in~\cite{rudi2017generalization}, gives
\begin{equation}
\label{eq:EM}
\begin{aligned}
    E_M &= \big\|(L + \alpha^2)^{-1/2} (L_M - L) (L + \alpha^2)^{-1/2}\big\| \\
    &\leq c \Big(\frac{\beta}{M \alpha^2} + \sqrt{\frac{\beta}{M \alpha^2}}\Big), \quad \beta = \log\frac{c}{\alpha^2 \delta}.
\end{aligned}
\end{equation}
If $E_M \leq \frac{1}{2}$, then $L_M + \alpha^2 \succeq \frac{1}{2} (L + \alpha^2)$, so that $\|(L_M + \alpha^2)^{-1} (L + \alpha^2)^{1/2}\| \leq \sqrt{2} / \alpha$, and since $\|(L + \alpha^2)^{-1/2} L^\theta\| \leq 1$ for $\theta \geq \frac{1}{2}$,
\begin{equation}
\label{eq:rf_bound}
    \|s_M^\alpha - s_r^\alpha\|_{L^2(r)} \leq \sqrt{2}\, \alpha E_M \|g\|.
\end{equation}

\paragraph{Sample error.}
Let $A_{MN} = C_M^{1/2} T_N C_M^{1/2}$ and $P = (A_M + \alpha^2)^{-1/2} C_M^{1/2}$.
By Lemmas~\ref{lem:separate} and~\ref{lem:infinite}, $\hat{s} = C_M^{1/2} \hat{\gamma}$ and $s_M^\alpha = C_M^{1/2} \gamma_M$ with
\begin{equation*}
\begin{aligned}
    \hat{\gamma} &= -(A_{MN} + \alpha^2)^{-1} C_M^{1/2} \zeta_N, \\
    \gamma_M &= -(A_M + \alpha^2)^{-1} C_M^{1/2} \zeta,
\end{aligned}
\end{equation*}
so that
\begin{equation*}
\begin{aligned}
    \hat{\gamma} - \gamma_M &= -(A_{MN} + \alpha^2)^{-1} C_M^{1/2} \varepsilon, \\
    \varepsilon &= (\zeta_N - \zeta) + (T_N - T) s_M^\alpha,
\end{aligned}
\end{equation*}
and $\|\hat{s} - s_M^\alpha\|_{L^2(r)} = \|A_M^{1/2} (\hat{\gamma} - \gamma_M)\|$.
Let
\begin{equation}
\label{eq:EN_def}
    E_N = \big\|(A_M + \alpha^2)^{-1/2} (A_{MN} - A_M) (A_M + \alpha^2)^{-1/2}\big\|.
\end{equation}
If $E_N \leq \frac{1}{2}$, then $\|(A_M + \alpha^2)^{1/2} (A_{MN} + \alpha^2)^{-1} (A_M + \alpha^2)^{1/2}\| \leq 2$, and since $\|A_M^{1/2} (A_M + \alpha^2)^{-1/2}\| \leq 1$,
\begin{equation}
\label{eq:sample_reduction}
    \|\hat{s} - s_M^\alpha\|_{L^2(r)} \leq 2 \|P \varepsilon\|.
\end{equation}
Here, $\varepsilon$ is the average of the $N$ i.i.d.\ centered elements $u_k - \mathbb{E}[u_k]$ with
\begin{equation*}
\begin{aligned}
    u_k = {} & \nabla k_\tau(z_k - \cdot) + k_\tau(\cdot - z_k)\, s_r(z_k) \\
    & + k_\tau(\cdot - z_k)\, (s_M^\alpha - s_r)(z_k),
\end{aligned}
\end{equation*}
and, conditionally on the centers, $A_{MN} - A_M$ is an average of $N$ i.i.d.\ centered self-adjoint operators on the range of $C_M^{1/2}$, whose dimension is at most $MD$.
It remains to bound $\|P \varepsilon\|$ and $E_N$, for which we use $\rho = r$ through two estimates.

\emph{Effective dimension.}
The variance of the second term of $u_k$ is controlled by the effective dimension of $L$.
Since $\mu^2 / (\mu^2 + \alpha^2) \leq \mu / (2\alpha)$ for the eigenvalues $\mu$ of $L_\tau$, it satisfies
\begin{equation*}
    \mathcal{N} = \operatorname{tr}\big((L + \alpha^2)^{-1} L\big) \leq \frac{\operatorname{tr}(L_\tau)}{2\alpha} = \frac{D}{2\alpha}.
\end{equation*}
If $E_M \leq \frac{1}{2}$, then $(L_M + \alpha^2)^{-1} \preceq 2 (L + \alpha^2)^{-1}$, so that $\operatorname{tr}((A_M + \alpha^2)^{-1} A_M) = \operatorname{tr}((L_M + \alpha^2)^{-1} L_M) \leq 2 \operatorname{tr}((L + \alpha^2)^{-1} L_M)$, whose expectation over the centers is $2 \mathcal{N} \leq D / \alpha$, and Markov's inequality gives
\begin{equation}
\label{eq:trace_bound}
    \operatorname{tr}\big((A_M + \alpha^2)^{-1} A_M\big) \leq \frac{D}{\alpha \delta}.
\end{equation}

\emph{Norm of $P$.}
Let $E_M' = \|(T + \alpha)^{-1/2} (C_M - T) (T + \alpha)^{-1/2}\|$.
Since $\|(T + \alpha)^{-1/2} k_\tau(\cdot - c)\, v\|^2 \leq \|v\|_2^2 / \alpha$ for $v \in \mathbb{R}^D$, the Bernstein inequality for self-adjoint operators~\cite{minsker2017some} gives
\begin{equation}
\label{eq:EMprime}
    E_M' \leq c \Big(\frac{\beta'}{M \alpha} + \sqrt{\frac{\beta'}{M \alpha}}\Big), \quad \beta' = \log\frac{c}{\alpha \delta}.
\end{equation}
If $E_M' \leq \frac{1}{2}$, then $C_M \preceq \frac{3}{2} T + \frac{\alpha}{2}$, so that $A_M = C_M^{1/2} T C_M^{1/2} \succeq \frac{2}{3} C_M^2 - \frac{\alpha}{3} C_M$, and since $2 \mu^2 - 2 \alpha \mu + 3 \alpha^2 > 0$ for all $\mu$, we have $\alpha C_M \preceq 3 (A_M + \alpha^2)$, so that $\|P\|^2 = \|(A_M + \alpha^2)^{-1/2} C_M (A_M + \alpha^2)^{-1/2}\|$ satisfies
\begin{equation}
\label{eq:P_norm}
    \|P\|^2 \leq \frac{3}{\alpha}.
\end{equation}

\emph{Bounds.}
By~\eqref{eq:P_norm}, \eqref{eq:trace_bound}, $\operatorname{tr}(P T P^*) = \operatorname{tr}((A_M + \alpha^2)^{-1} A_M)$ and $\sup_x \|s_r(x)\|_2 \leq \|s_r\|_{\mathcal{H}_\tau^D} \leq \|f_r\|$, the three terms of $u_k$ satisfy
\begin{equation*}
\begin{aligned}
    & \|P\, \nabla k_\tau(z - \cdot)\|^2 \leq \frac{6D}{\tau \alpha}, \\
    & \mathbb{E}\|P\, k_\tau(\cdot - z)\, s_r(z)\|^2 \leq \|f_r\|^2 \operatorname{tr}(P T P^*) \leq \frac{D \|f_r\|^2}{\alpha \delta}, \\
    & \mathbb{E}\|P\, k_\tau(\cdot - z)\, (s_M^\alpha - s_r)(z)\|^2 \\
    & \quad \leq \frac{3}{\alpha} \|s_M^\alpha - s_r\|_{L^2(r)}^2 \leq \frac{3 \|f_r\|^2}{\alpha}.
\end{aligned}
\end{equation*}
Thus $\mathbb{E}\|P u_k\|^2 \leq V' / \alpha$ with $V' = 18D/\tau + 3D \|f_r\|^2 / \delta + 9 \|f_r\|^2$, and Chebyshev's inequality and~\eqref{eq:sample_reduction} give
\begin{equation}
\label{eq:sample_bound_d3}
    \|\hat{s} - s_M^\alpha\|_{L^2(r)} \leq 2 \|P \varepsilon\| \leq 2 \sqrt{\frac{V'}{\delta N \alpha}}.
\end{equation}
Moreover, the summands of $A_{MN} - A_M$ are bounded by $\|P\, k_\tau(\cdot - z)\|^2 \leq 3 / \alpha$, so that the matrix Bernstein inequality~\cite{tropp2012user} applied to~\eqref{eq:EN_def} gives
\begin{equation}
\label{eq:EN_d3}
    E_N \leq c \Big(\frac{\beta_N}{N \alpha} + \sqrt{\frac{\beta_N}{N \alpha}}\Big), \quad \beta_N = \log\frac{2 M D}{\delta}.
\end{equation}

\paragraph{Balancing the errors.}
With $\alpha = N^{-1/(2\nu + 2)}$, we have $N \alpha = N^{(2\nu + 1)/(2\nu + 2)}$ and $M \alpha \geq M \alpha^2 \geq c_0 N^{(2\nu - 1)/(2\nu + 2)} \log N \geq c_0 \log N$, while $\beta$, $\beta'$ and $\beta_N$ are $O(\log N)$.
Hence, for $c_0$ and $N$ large enough, \eqref{eq:EN_d3}, \eqref{eq:EM} and~\eqref{eq:EMprime} show that $E_N$, $E_M$ and $E_M'$ are at most $\frac{1}{2}$ and $\beta \leq M \alpha^2$, so that $\alpha E_M \leq 2c \sqrt{\beta / M}$.
With probability at least $1 - 5\delta$, \eqref{eq:error_decomposition} and the bounds~\eqref{eq:sample_bound_d3} on the sample error, \eqref{eq:rf_bound} on the random-feature error and~\eqref{eq:bias_bound} on the bias, with $2\theta = \nu + \frac{1}{2}$ and $\|g\| \leq \|f_r\|$, give
\begin{equation*}
\begin{aligned}
    \|\hat{s} - s_r\|_{L^2(r)} \leq {} & 2 \sqrt{\frac{V'}{\delta N \alpha}} + 2 \sqrt{2}\, c \|f_r\| \sqrt{\frac{\beta}{M}} \\
    & + \alpha^{\nu + 1/2} \|f_r\|.
\end{aligned}
\end{equation*}
Each term is $O(N^{-(\nu + 1/2)/(2\nu + 2)})$ for a fixed $\delta$, which proves the claim.
\hfill$\square$

\paragraph{Derivative noise and its bound.}
Unlike the noise in kernel ridge regression~\cite{rudi2017generalization}, the element $\varepsilon$ in the sample error contains $\zeta_N - \zeta$, an average of derivatives $\nabla k_\tau(z_k - \cdot)$ of the kernel, which has no counterpart in regression.
As in the analyses of kernel score estimators~\cite{sriperumbudur2017density,zhou2020nonparametric}, we control it through the bound $\|\nabla k_\tau(z - \cdot)\|^2 = 2D/\tau$, here combined with the norm of $P$ for the random basis, whereas the other terms of $u_k$ are treated as in regression.

\subsection{Proof of Theorem~\texorpdfstring{\ref{thm:mixed}}{\getrefnumber{thm:mixed}}}
\label{app:proof_d4}

Let $r \in \{p, q\}$.
Since $\rho = \frac{1}{2}(p + q) \geq \frac{1}{2} r$, we have
\begin{equation*}
\begin{aligned}
    \langle f, C f \rangle &= \mathbb{E}_{Y \sim \rho}\big[\|f(Y)\|_2^2\big] \\
    &\geq \tfrac{1}{2} \mathbb{E}_{X \sim r}\big[\|f(X)\|_2^2\big] = \tfrac{1}{2} \langle f, T f \rangle,
\end{aligned}
\end{equation*}
\ie, $C \succeq \frac{1}{2} T$, and Douglas' lemma~\cite{douglas1966majorization} gives $T^{1/2} = C^{1/2} Z$ for an operator $Z$ with $\|Z\| \leq \sqrt{2}$.
Hence, by Assumption~\ref{asm:source} with $\nu \geq \frac{1}{2}$,
\begin{equation*}
    s_r = T^{1/2} \big(T^{\nu - 1/2} f_r\big) = C^{1/2} w, \quad \|w\| \leq \sqrt{2} \|f_r\|,
\end{equation*}
with $w = Z\, T^{\nu - 1/2} f_r$.
Since $(S_r^* C^{1/2}) (S_r^* C^{1/2})^* = L$, the polar decomposition $S_r^* C^{1/2} = L^{1/2} U$, with a partial isometry $U$, gives $s_r = L^\theta g$ with $\theta = \frac{1}{2}$, $g = U w$ and $\|g\|_{L^2(r)} \leq \|w\|$.
We bound the three terms of~\eqref{eq:error_decomposition} as in Appendix~\ref{app:proof_d3}, with the same notation.

\paragraph{Bias.}
By~\eqref{eq:bias_bound} with $\theta = \frac{1}{2}$ and $\|g\| \leq \|w\|$,
\begin{equation}
\label{eq:bias_bound_d4}
    \|s_r^\alpha - s_r\|_{L^2(r)} \leq \alpha \|w\|.
\end{equation}

\paragraph{Random-feature error.}
By~\eqref{eq:rf_bound}, which does not use $\rho = r$, and $\|g\| \leq \|w\|$,
\begin{equation}
\label{eq:rf_bound_d4}
    \|s_M^\alpha - s_r^\alpha\|_{L^2(r)} \leq \sqrt{2}\, \alpha E_M \|w\|,
\end{equation}
where $E_M$ satisfies~\eqref{eq:EM} with probability at least $1 - \delta$.

\paragraph{Sample error.}
We use~\eqref{eq:sample_reduction} if $E_N \leq \frac{1}{2}$, with $E_N$ defined in~\eqref{eq:EN_def}, and now only $\|P\| \leq 1 / \alpha$, so that $\|P\, k_\tau(\cdot - z)\, v\| \leq \|v\|_2 / \alpha$ for $v \in \mathbb{R}^D$, and the matrix Bernstein inequality~\cite{tropp2012user} applied to~\eqref{eq:EN_def} gives
\begin{equation}
\label{eq:EN_d4}
    E_N \leq c \Big(\frac{\beta_N}{N \alpha^2} + \sqrt{\frac{\beta_N}{N \alpha^2}}\Big), \quad \beta_N = \log\frac{2 M D}{\delta}.
\end{equation}
For the three terms of $u_k$, we use $\|\nabla k_\tau(z - \cdot)\|^2 = 2D/\tau$, $\sup_x \|s_r(x)\|_2 \leq \|s_r\|_{\mathcal{H}_\tau^D} \leq \|C^{1/2}\| \|w\| \leq \|w\|$ and $\|s_M^\alpha - s_r\|_{L^2(r)} = \alpha^2 \|(L_M + \alpha^2)^{-1} s_r\| \leq \|w\|$, so that $\mathbb{E}\|P u_k\|^2 \leq V / \alpha^2$ with $V = 6D/\tau + 6 \|w\|^2$, and Chebyshev's inequality and~\eqref{eq:sample_reduction} give
\begin{equation}
\label{eq:sample_bound_d4}
    \|\hat{s} - s_M^\alpha\|_{L^2(r)} \leq 2 \|P \varepsilon\| \leq 2 \sqrt{\frac{V}{\delta N \alpha^2}}.
\end{equation}

\paragraph{Balancing the errors.}
With $\alpha^2 = \lambda / M = N^{-1/2}$, we have $N \alpha^2 = N^{1/2}$ and $M \alpha^2 \geq c_0 \log N$, while $\beta = O(\log N)$ and, since $M \leq N$, $\beta_N = O(\log N)$.
Hence, for $c_0$ and $N$ large enough, \eqref{eq:EN_d4} and~\eqref{eq:EM} show that $E_N \leq \frac{1}{2}$, $E_M \leq \frac{1}{2}$ and $\beta \leq M \alpha^2$, so that $\alpha E_M \leq 2c \sqrt{\beta / M}$.
With probability at least $1 - 3\delta$, \eqref{eq:error_decomposition} and the bounds~\eqref{eq:sample_bound_d4} on the sample error, \eqref{eq:rf_bound_d4} on the random-feature error and~\eqref{eq:bias_bound_d4} on the bias give
\begin{equation*}
\begin{aligned}
    \|\hat{s} - s_r\|_{L^2(r)} \leq {} & 2 \sqrt{\frac{V}{\delta N \alpha^2}} + 2 \sqrt{2}\, c \|w\| \sqrt{\frac{\beta}{M}} \\
    & + \alpha \|w\|.
\end{aligned}
\end{equation*}
Each term is $O(N^{-1/4})$ for a fixed $\delta$, which proves the claim.
\hfill$\square$

\paragraph{Centers from the mixture.}
In contrast to~\cite{rudi2017generalization}, the centers of Theorem~\ref{thm:mixed} are drawn from the mixture $\rho = \frac{1}{2}(p + q)$ rather than from the distribution $r$ of the samples, and they are shared by the two estimators $\hat{s}_p$ and $\hat{s}_q$.
We handle this through the domination $C \succeq \frac{1}{2} T$ and Douglas' lemma, which transfer the source condition from $T$ to $C$ for both $r = p$ and $r = q$, and through a sample-error bound that only uses $\|P\| \leq 1/\alpha$.
The rate of Theorem~\ref{thm:mixed} does not improve for $\nu > \frac{1}{2}$, since higher smoothness does not transfer from $T$ to $C$ in general. Indeed, $C \succeq \frac{1}{2} T$ does not imply the corresponding inequality for higher powers, since $C$ and $T$ need not commute and $x \mapsto x^s$ is operator monotone only for $s \in [0, 1]$.

\section{Experimental Details}
\label{app:details}

\subsection{Two-Dimensional Distributions}
\label{app:details_2d}

Table~\ref{tab:details_2d} lists the settings of the experiments in Section~\ref{subsec:exp_2d}.

\paragraph{Target distributions.}
The Swiss roll is the curve $t\, (\cos t, \sin t)$ with $t$ uniform on $[\frac{\pi}{2}, \frac{9\pi}{2}]$, rescaled to $[-1, 1]^2$, and the checkerboard consists of the eight alternate cells of a $4 \times 4$ grid on $[-1, 1]^2$, both perturbed by Gaussian noise with the standard deviations of Table~\ref{tab:details_2d}.

\paragraph{Generator.}
The one-step generator $f_\theta$ is an MLP with three hidden layers of width $256$ and SiLU activations that maps $\epsilon \sim \mathcal{N}(0, I_{32})$ to $\mathbb{R}^2$, \ie, $C = 32$ and $D = 2$.

\paragraph{Training.}
All methods are applied directly in the data space, without feature encoder and without the normalizations of Appendix~\ref{app:implementation}, train the same generator from the same initialization with $N_q = N_p = 500$ fresh samples per iteration, and differ only in the update direction.

\paragraph{Update directions.}
For NKSME, the score difference is estimated on each mini-batch with $M = 128$ random centers, half of which are generated and half target samples, and with $\tau$ computed from all pairs of generated and target samples as in Algorithm~\ref{alg:train}, and the update direction is the estimated score difference rescaled to $-\frac{\tau}{2}\, g_i$, as in Appendix~\ref{app:implementation}.
For the baselines, the drifting field is computed as in the code of~\cite{deng2026driftingcode}, with the kernels of Table~\ref{tab:details_2d}, one temperature in the units of the data, and the kernel weights normalized over both the attracting and repelling samples and the generated samples.

\paragraph{Visualization.}
The figures show $5000$ samples of the final generator and of the target distribution.

\begin{table}[h]
    \centering
    \small
    \caption{Settings of the experiments on two-dimensional distributions.}
    \label{tab:details_2d}
    \setlength{\tabcolsep}{3pt}
    \begin{tabular}{@{}ll@{}}
        \toprule
        Generator & MLP $32$--$256$--$256$--$256$--$2$, \\
         & SiLU ($1.4 \times 10^5$ parameters) \\
        Noise distribution & $\mathcal{N}(0, I_{32})$ \\
        Noise of the targets & $0.03$ (Swiss roll), \\
         & $0.05$ (checkerboard) \\
        Sample sizes $N_q = N_p$ & $500$ \\
        Training iterations & $10^4$ \\
        Optimizer & Adam, learning rate $10^{-3}$, \\
         & no schedule, no EMA \\
        Number of centers $M$ (ours) & $128$ ($64$ generated + $64$ real) \\
        Temperature $\kappa$ (ours) & $0.08$ \\
        Relative regularization $\lambda_0$ (ours) & $10^{-6}$ \\
        Kernel (Drifting) & $\exp(-\|x - y\| / 0.05)$ \\
        Kernel (KDE plug-in) & $\exp(-\|x - y\|^2 / 0.05)$ \\
        Plotted samples & $5000$ \\
        Random seed & $42$ \\
        \bottomrule
    \end{tabular}
\end{table}

\subsection{Implementation in Feature Space}
\label{app:implementation}

Our implementation builds on the official code release of the drifting model~\cite{deng2026generative,deng2026driftingcode} and on the open-source implementations~\cite{driftin2026,falahati2026driftxpress}.
In feature space, we follow the implementation of the drifting model and change only the computation of the update direction.

\paragraph{Grouping.}
As in the drifting model~\cite{deng2026generative,deng2026driftingcode}, each encoder provides several feature maps, and the feature map $m$ consists of $L_m$ spatial locations with $D_m$ channels each.
At every location of every feature map, the $N_q$ generated and $N_p$ real feature vectors of a group form a separate problem, and the update directions of different problems are computed independently (Section~\ref{subsec:conditional}).

When a group spans several GPUs, its $M$ centers are shared by all GPUs, each of which contributes an equal share of the generated and real centers.
Since $K$ and $G$ are averages over the samples, each GPU computes the sums over its own samples, which are summed over all GPUs, so that every GPU solves exactly the linear systems of the group and evaluates the update directions only at its own generated samples.
Apart from the centers and these sums, no features are exchanged between GPUs, and the cost per GPU does not grow with the number of GPUs.

In our experiments, a group consists of the samples of one GPU ($N_g = 8$) or of all GPUs ($N_g = 1$).
For unconditional generation, the samples of a group are drawn at random, and for class-conditional generation, a group contains the samples of one class, which is drawn for each GPU with $N_g = 8$ and shared by all GPUs with $N_g = 1$ (Appendix~\ref{app:conditional}).

\paragraph{Kernel centers.}
The indices of the samples that serve as centers are drawn at every iteration and are shared by the problems of all feature maps with the same number of channels.
With several temperatures, each temperature uses its own bandwidth $\tau$.
Its centers are either drawn independently for each temperature, which reduces the variance of the update directions, or shared by all temperatures, which is cheaper.
Since this variance is also averaged over the $N_g$ groups of a step, we draw the centers independently for each temperature if $N_g < 16$ and share them otherwise.
In all our experiments, $N_g \leq 8$, so that each temperature uses its own centers.

\paragraph{Normalization of the features.}
As in the drifting model~\cite{deng2026generative,deng2026driftingcode}, the features of each feature map $m$ are divided by a scale $S_m$ such that the average distance between a generated sample and the samples of its problem is $\sqrt{D_m}$, and we denote the normalized features by $\tilde{x}_i$ and $\tilde{y}_k$.

\paragraph{Estimation of $\tau$.}
For each problem, NKSME is computed as in Algorithm~\ref{alg:train} from the normalized features $\tilde{x}_i$ and $\tilde{y}_k$.
The only difference concerns the bandwidth $\tau$.
In Algorithm~\ref{alg:train}, $\tau$ is proportional to the average squared distance between the generated and the target samples.
We replace this average by an unbiased estimate from the distances between $M$ randomly chosen generated samples and all target samples of the problem, and these generated samples are also used to estimate $S_m$.
For a group within one GPU, they contain the generated centers, so that their distances are reused for the kernel matrices.
For a group that spans several GPUs, each GPU uses $M$ of its own generated samples and its own target samples, and the sums of these distances are added up over all GPUs.

\paragraph{Choice of $\lambda$.}
As in Algorithm~\ref{alg:train}, $\lambda_r = \lambda_0 \|K_r\|_F$ for $r \in \{p, q\}$, and $A_r = K_r + \lambda_r I$ is the matrix of~\eqref{eq:theta_pq}.
Let $\sigma_1$ be the largest eigenvalue of $K_r$.
Since the eigenvalues of $A_r$ lie in $[\lambda_r, \sigma_1 + \lambda_r]$ and $\sigma_1 \leq \|K_r\|_F$, its condition number satisfies
\begin{equation*}
    \operatorname{cond}(A_r) \leq \frac{\sigma_1 + \lambda_r}{\lambda_r} \leq 1 + \frac{1}{\lambda_0}.
\end{equation*}
Hence the relative regularization factor $\lambda_0$ also bounds the condition number of the linear systems, independently of the scale of the data.
In our experiments, the Cholesky factorization in single precision succeeds for $\lambda_0 = 10^{-6}$ but fails for $\lambda_0 = 10^{-7}$, where the matrices become numerically singular.

\paragraph{Solving the linear systems.}
The inverses in~\eqref{eq:theta_pq} are never formed explicitly.
Since $A_r$ is symmetric and positive definite, it has a unique Cholesky factorization $A_r = L_r L_r^T$, where $L_r$ is lower triangular with positive diagonal entries.
Computing $L_r$ takes about $\frac{1}{3} M^3$ floating-point operations, half the cost of an LU factorization, and avoids forming $A_r^{-1}$, which is also numerically more stable.

The update directions only require the products $W_r = H_q \Theta_r^* = -H_q A_r^{-1} G_r^T \in \mathbb{R}^{N_q \times D}$ of Algorithm~\ref{alg:train}, which can be evaluated in two orders.
\begin{itemize}
    \item \emph{Right solve.} We obtain $\Theta_r^* = -A_r^{-1} G_r^T$ from the two triangular systems $L_r Z_r = -G_r^T$ and $L_r^T \Theta_r^* = Z_r$ with $D$ right-hand sides, and then form $W_r = H_q \Theta_r^*$, in $O(M^2 D + M N_q D)$.
    \item \emph{Left solve.} We solve $L_r Z_r = H_q^T$ and $L_r^T Y_r = Z_r$ with $N_q$ right-hand sides, which gives $Y_r = A_r^{-1} H_q^T$ since $A_r$ is symmetric, and then form $W_r = -Y_r^T G_r^T$, in $O(M^2 N_q + M N_q D)$.
\end{itemize}
Both orders give the same result in exact arithmetic.
Since triangular solves are slower than matrix multiplications on GPUs, we use the order with fewer right-hand sides in the triangular solves, \ie, the right solve when $D < N_q$ and the left solve otherwise.
The factorizations of all problems, \ie, of all feature maps, locations, groups and temperatures, are independent and are computed in one batched call.

\paragraph{Update directions.}
The update direction of the generated sample $i$ is
\begin{equation*}
    v_i = \frac{\tau}{2} \big(\hat{s}_p(\tilde{x}_i) - \hat{s}_q(\tilde{x}_i)\big) = -\frac{\tau}{2}\, g_i,
\end{equation*}
which amounts to dropping the factor $2 / \tau$ of the derivative of the Gaussian kernel in $G$.
For the KDE plug-in estimator with the Gaussian kernel, the same scaling turns each score into a kernel-weighted average of differences between samples, as in the drifting field, so that the update directions of all methods are expressed in the same units.

\paragraph{Aggregation of the gradient estimators.}
The remaining components also follow the drifting model~\cite{deng2026generative,deng2026driftingcode} and are shared by all methods.
The update directions of each feature map are rescaled to unit root mean square, \ie, $\bar{v}_i = v_i / \beta_m$, where $\beta_m^2$ is the average of $\|v_i\|^2 / D_m$ over all generated samples and problems of the map, and the normalized update directions of several temperatures are summed.

Finally, with the feature map $\phi_m^\ell$ at the location $\ell$ and the corresponding normalized update direction $\bar{v}_i^{m, \ell}$, the generator is updated with the aggregated gradient estimator
\begin{equation*}
\begin{aligned}
    \widehat{\nabla}_\theta \mathcal{L} = -\sum_m & \frac{2}{N_q L_m D_m} \sum_{i=1}^{N_q} \sum_{\ell=1}^{L_m} \\
    & (\bar{v}_i^{m, \ell})^T\, \frac{\partial}{\partial \theta} \frac{\phi_m^\ell(f_\theta(\epsilon_i))}{S_m},
\end{aligned}
\end{equation*}
where $\bar{v}_i^{m, \ell}$ is treated as a constant, so that the generator moves along the negative estimated score difference, up to positive factors, as in Algorithm~\ref{alg:train}.

\subsection{CIFAR-10}
\label{app:details_cifar}

Table~\ref{tab:details_cifar} lists the settings of the experiments in Sections~\ref{subsec:exp_image}, \ref{subsec:exp_cond} and~\ref{subsec:exp_ablation}.
All methods share all settings except for the update direction and its kernel parameters.

\paragraph{Data and generator.}
We train on the $50{,}000$ training images, scaled to $[-1, 1]$, with random horizontal flips, and with the samples per problem, centers and temperatures of Table~\ref{tab:details_cifar}.
The generator is a UNet that follows the architecture of DDPM~\cite{ronneberger2015u,ho2020denoising}, as implemented in~\cite{driftin2026}, and its configuration is given in Table~\ref{tab:generator}.
It maps noise $\epsilon \sim \mathcal{N}(0, I)$ of size $3 \times 32 \times 32$, \ie, $C = D = 3072$, to an image of the same size in a single forward pass.
Each residual block consists of two $3 \times 3$ convolutions with group normalization and SiLU activations, and the second normalization is modulated by a scale and a shift computed from a $512$-dimensional embedding.
The time input of the DDPM architecture is fixed to zero, so that this embedding is constant for unconditional generation, and a learned class embedding is added to it for class-conditional generation.

\begin{table}[h]
    \centering
    \small
    \caption{Configuration of the generator.}
    \label{tab:generator}
    \begin{tabular}{@{}ll@{}}
        \toprule
        Input & white noise, $3 \times 32 \times 32$ \\
        Output & RGB image, $3 \times 32 \times 32$ \\
        Base channels & $128$ \\
        Channel multipliers & $(1, 2, 2, 2)$ \\
        Resolutions & $32, 16, 8, 4$ \\
        Residual blocks per resolution & $2$ (down), $3$ (up) \\
        Self-attention & at $16 \times 16$ and in the \\
         & middle block, $4$ heads \\
        Normalization & GroupNorm, $32$ groups \\
        Embedding dimension & $512$ \\
        Time input & fixed to $0$ \\
        Class embedding & learned, $512$-dimensional \\
         & (class-conditional only) \\
        Dropout & $0$ \\
        Parameters & about $38$M \\
        \bottomrule
    \end{tabular}
\end{table}

\paragraph{Feature encoders.}
All encoders are frozen, and the generated and real images, in $[-1, 1]$, are resized bilinearly from $32 \times 32$ to the input size of each encoder in Table~\ref{tab:details_cifar}.
\begin{itemize}
    \item \textbf{DINOv3 ViT-B/16}~\cite{simeoni2025dinov3}. We use the small feature set of~\cite{falahati2026driftxpress}.
The image is mapped to $[0, 1]$, normalized with the ImageNet mean and standard deviation, and resized to $112 \times 112$, which gives $7 \times 7$ patch tokens of dimension $768$.
The token maps of the transformer blocks $3$, $6$, $9$ and $12$ are average-pooled to $4 \times 4$ locations, and for each of them we use the $16$ per-location vectors, their global mean and standard deviation, and their means and standard deviations over $2 \times 2$ and $4 \times 4$ patches, which gives seven feature maps with $28$ locations per block.
Together with the per-channel mean of the squared normalized input as one $3$-dimensional location, this gives $29$ feature maps with $113$ locations in total.
As in~\cite{falahati2026driftxpress}, the gradient estimator of each feature map sums over its locations, \ie, without the factor $1 / L_m$.
    \item \textbf{MAE-640}. This is the ResNet encoder of~\cite{he2022masked,deng2026generative,deng2026driftingcode} with a base width of $640$ channels and $(3, 4, 6, 3)$ residual blocks in its four stages, pre-trained on ImageNet in pixel space.
It takes the image in $[-1, 1]$, resized to $256 \times 256$ and split into $8 \times 8$ pixel patches, \ie, a $32 \times 32$ grid of $192$ channels.
We use its feature set of~\cite{deng2026driftingcode}, \ie, for the outputs of the stem, of the four stages and of every second residual block, with $640$, $1280$, $2560$ and $5120$ channels at resolutions $32 \times 32$ to $4 \times 4$, the per-location features, their global mean and standard deviation and their means and standard deviations over $2 \times 2$ and $4 \times 4$ patches, together with the root mean square of the input patches, which gives $85$ feature maps with up to $5120$ channels.
\end{itemize}

\paragraph{Baselines.}
Both baselines are computed in the same pipeline, with the same problems, normalization of the features, normalization of the update direction and gradient estimator.
\begin{itemize}
    \item \textbf{Drifting model}~\cite{deng2026generative}. It uses the kernel $\exp\big(-\|\tilde{x} - \tilde{y}\| / (\kappa \sqrt{D_m})\big)$ on the normalized features with the three temperatures $\kappa \in \{0.02, 0.05, 0.2\}$ of~\cite{deng2026generative,deng2026driftingcode}.
Since the normalized features have an average distance of $\sqrt{D_m}$, this is the kernel $\exp(-r / \kappa)$ of~\cite{deng2026driftingcode} in the distance $r$ relative to the average distance.
    \item \textbf{KDE plug-in}. It uses the Gaussian kernel $\exp\big(-\|\tilde{x} - \tilde{y}\|^2 / (\kappa D_m)\big)$ with the same three temperatures.
\end{itemize}
In both cases, as in~\cite{deng2026driftingcode}, the kernel weights are normalized both over the real and generated samples that attract and repel a generated sample and over the generated samples at which the field is evaluated, a generated sample does not repel itself, and the update directions of the three temperatures are normalized and summed as described above.

\paragraph{Optimization.}
As listed in Table~\ref{tab:details_cifar}, we use AdamW with $(\beta_1, \beta_2) = (0.9, 0.999)$, no weight decay, a constant learning rate without warm-up, namely $10^{-4}$ for the comparisons of unconditional and class-conditional generation in Tables~\ref{tab:cifar} and~\ref{tab:cifar_cond} and $2 \times 10^{-4}$ for the ablation studies in Table~\ref{tab:ablation}, and gradient clipping at norm $2$, and train all models for $20{,}000$ steps.
The reported samples are generated with an exponential moving average (EMA) of the generator weights.
The generator and the encoders are evaluated in bfloat16 mixed precision, whereas the update directions are computed in single precision, with TensorFloat-32 matrix products.

\paragraph{Evaluation.}
As listed in Table~\ref{tab:details_cifar}, FID~\cite{heusel2017gans} and IS~\cite{salimans2016improved} are computed with $50{,}000$ samples of the EMA generator at the end of training, without checkpoint selection, and FID against the statistics of the $50{,}000$ training images, with $5{,}000$ samples per class for class-conditional generation.
We use the TensorFlow-compatible Inception network of the \texttt{torch-fidelity} library~\cite{obukhov2020torchfidelity}, and convert the generated images to $8$ bits by truncation, as in the evaluation code of~\cite{deng2026driftingcode}.

\begin{table}[h]
    \centering
    \small
    \caption{Settings of the experiments on CIFAR-10.}
    \label{tab:details_cifar}
    \begin{tabular}{@{}ll@{}}
        \toprule
        Generator & UNet~\cite{driftin2026} ($38$M parameters) \\
        Noise distribution & $\mathcal{N}(0, I_{3072})$ \\
        Feature encoders & DINOv3 ViT-B/16, \\
         & MAE-640 (pixel) \\
        Encoder input resolution & $112 \times 112$ (DINOv3), \\
         & $256 \times 256$ (MAE), bilinear \\
        Data augmentation & horizontal flip \\
        Samples per problem & $N_q = N_p = 512$ ($N_g = 8$) \\
         & or $4096$ ($N_g = 1$) \\
        Number of centers $M$ & $128$ ($N_q = 512$) or \\
         & $256$ ($N_q = 4096$; $128$ \\
         & in the ablations), \\
         & half generated, half real \\
        Temperatures $\kappa$ & $\{2, 6, 16\}$ ($N_q = 512$), \\
         & $\{0.4, 0.8, 2\}$ (unconditional, \\
         & $N_q = 4096$), $\{0.8, 2, 6\}$ \\
         & (class-conditional, $N_q = 4096$) \\
        Relative regularization $\lambda_0$ & $10^{-6}$ \\
        Training steps & $20{,}000$ (all runs) \\
        Optimizer & AdamW, no weight decay \\
        Learning rate & $10^{-4}$ (Tables~\ref{tab:cifar} \\
         & and~\ref{tab:cifar_cond}), $2 \times 10^{-4}$ \\
         & (ablations), constant \\
        Gradient clipping & $2$ \\
        EMA decay & $0.999$ \\
        FID samples and reference & $50{,}000$, training set \\
        GPUs per node & $8 \times$ NVIDIA H200 SXM5 \\
         & ($141$~GB) \\
        CPUs per node & $2 \times$ AMD EPYC 9655 \\
         & ($96$ cores, $2.6$~GHz) \\
        \bottomrule
    \end{tabular}
\end{table}

\subsection{Class-Conditional Training and Guidance}
\label{app:conditional}

For class-conditional generation, each group of Appendix~\ref{app:implementation} contains the samples of one class, which realizes the class-conditional training of Section~\ref{subsec:conditional}.
For a group of class $c$, we draw $N_q$ generated samples $x_i^c = f_{\theta}(\epsilon_i, c)$, $i = 1, \dots, N_q$, and $N_p$ target samples $y_k^c \sim p(\cdot \mid c)$, $k = 1, \dots, N_p$.
We apply NKSME as in Section~\ref{subsec:training}, with centers drawn among the samples of the group and with its own bandwidth and regularization parameters, which gives the estimators $\hat{s}_q(\cdot \mid c)$ and $\hat{s}_p(\cdot \mid c)$.
The generator is then updated with $g_i^c = \hat{s}_q(x_i^c \mid c) - \hat{s}_p(x_i^c \mid c)$, averaged over all groups and all samples.
Since the classes of the groups are drawn uniformly at random, or, for the global problem, used equally often in a random order, this is a stochastic estimate of the gradient of the expected KL divergence of Section~\ref{subsec:conditional} with $\pi_c$ uniform, as for CIFAR-10.
Since the groups are processed independently, the cost is proportional to the number of groups, and the linear systems of different groups can be solved in one batched call.

\paragraph{Global problem.}
With $N_g = 1$, the class-conditional problem of a step consists of $N_q = N_p = 4096$ generated and real samples of one class $c$.
Compared with drawing the class of each step and the real images of that class independently at random, we make two choices that reduce the noise of the stochastic gradient.
\begin{itemize}
    \item \emph{Rotation of the classes.} The class of each step is taken from a random permutation of the ten classes, which is renewed after every ten steps and continued across epochs, so that every class is used exactly once in every ten consecutive steps. This removes the fluctuation of the class frequencies in the average of the gradients over the steps.
    \item \emph{Sampling without replacement.} The $4096$ real images of a step are drawn without replacement among the $5000$ training images of class $c$, so that no real image enters the target estimator $\hat{s}_p(\cdot \mid c)$ twice.
\end{itemize}
The problem is distributed over the eight GPUs as in Appendix~\ref{app:implementation}, which does not change the estimators.
Each GPU generates $512$ samples with the label $c$, takes a disjoint slice of $512$ of the real images, and contributes $M / 16$ of its generated and $M / 16$ of its real samples to the shared centers of each temperature, drawn with a common seed.

\paragraph{Classifier-free guidance.}
Classifier-free guidance~\cite{ho2021classifier} improves the fidelity of conditional samples, and typically the IS, by extrapolating from the unconditional distribution toward the conditional one.
As in the drifting model~\cite{deng2026generative}, it can be incorporated into training by comparing the generated samples of a class with a mixture of themselves and of unconditional data.
For a group of class $c$, we draw $U$ target samples $u_1, \dots, u_U \sim p$ regardless of their labels, where $p$ denotes the unconditional target distribution, and give them the weight $w \geq 0$.
They enter only $K_q$ and $G_q$, which become
\begin{equation*}
\begin{aligned}
    K_q &= \frac{1}{N_q + w U} \big(H_q^T H_q + w H_u^T H_u\big), \\
    (G_q)_{dj} &= \frac{1}{N_q + w U} \Big(\sum_{i=1}^{N_q} \frac{\partial h_j}{\partial x^d}(x_i^c) + w \sum_{l=1}^{U} \frac{\partial h_j}{\partial x^d}(u_l)\Big),
\end{aligned}
\end{equation*}
where $(H_u)_{lj} = h_j(u_l)$, and $\lambda_q = \lambda_0 \|K_q\|_F$.
Then $\Theta_q^*$ of~\eqref{eq:theta_pq} is the NKSME of the mixture
\begin{equation*}
    \tilde{q}_c = (1 - \gamma)\, q(\cdot \mid c) + \gamma\, p, \quad \gamma = \frac{w U}{N_q + w U},
\end{equation*}
which is still evaluated only at the generated samples, \ie, $\hat{s}_q(x_i^c \mid c)$ is replaced by $h(x_i^c)\, \Theta_q^*$ in $g_i^c$.
The estimator $\hat{s}_p(\cdot \mid c)$, the centers, which never include $u_l$, and the bandwidth $\tau$ are unchanged, whereas the samples $u_l$ enter the estimate of the scale $S_m$ with the weight $w$.
The population update direction vanishes when $\tilde{q}_c = p(\cdot \mid c)$, \ie, when
\begin{equation*}
    q(\cdot \mid c) = \omega\, p(\cdot \mid c) + (1 - \omega)\, p, \quad \omega = \frac{1}{1 - \gamma} = 1 + \frac{w U}{N_q},
\end{equation*}
which is the guided target distribution of~\cite{deng2026generative} with the guidance scale $\omega \geq 1$.
Hence $\omega$ is obtained with $w = (\omega - 1) N_q / U$, and $w = 0$ recovers the class-conditional training above.
Guidance can also be applied to our class-conditional experiments on CIFAR-10, but is not used in this paper, and we will study it on larger datasets in future work.

\section{Additional Results on CIFAR-10}
\label{app:results}

\begin{figure*}[t]
    \centering
    \begin{subfigure}[t]{0.40\textwidth}
        \centering
        \includegraphics[width=\linewidth]{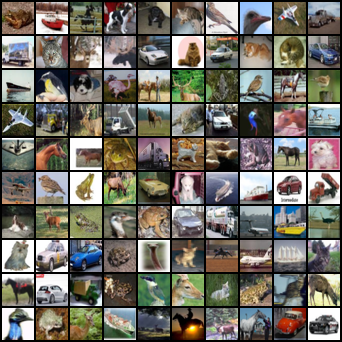}
        \caption{Real images}
    \end{subfigure}\hspace{0.05\textwidth}%
    \begin{subfigure}[t]{0.40\textwidth}
        \centering
        \includegraphics[width=\linewidth]{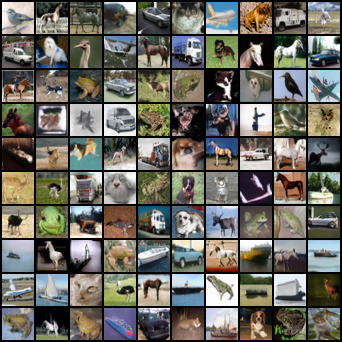}
        \caption{NKSME, MAE-640}
    \end{subfigure}
    \caption{Unconditional generation on CIFAR-10. (a) Real images. (b) NKSME, MAE-640.}
    \label{fig:samples_uncond}
\end{figure*}

\subsection{Comparison with Other Generators}
\label{app:comparison}

For reference, Table~\ref{tab:cifar_system} lists a typical result of one of the most influential works of each family of generative models reviewed in Appendix~\ref{sec:related}, namely
\begin{itemize}[leftmargin=*, nosep]
    \item diffusion models: DDPM~\cite{ho2020denoising},
    \item flow matching: Flow Matching~\cite{lipman2023flow},
    \item improved diffusion training and sampling: EDM~\cite{karras2022elucidating},
    \item consistency distillation: CD~\cite{song2023consistency},
    \item distribution matching distillation: DMD~\cite{yin2024one},
    \item GANs: StyleGAN2-ADA~\cite{karras2020training},
    \item consistency training: CT~\cite{song2023consistency},
    \item moment matching: IMM~\cite{zhou2025inductive},
    \item mean flows: MeanFlow~\cite{geng2025mean},
    \item drifting models: the drifting model~\cite{deng2026generative} and the KDE plug-in estimator,
    \item nonparametric kernel score matching (ours): the NKSME-based model.
\end{itemize}
In the table, ``Features'' indicates whether pre-trained feature networks, \eg, LPIPS~\cite{zhang2018unreasonable} or a feature encoder, are used during training, and ``Params'' is the number of parameters of the generator, with ``--'' if it is unknown.
FID values are given for unconditional (Unc.) and class-conditional (Cond.) generation, with ``--'' if the paper reports none.
The values of other methods are taken from the corresponding papers.
The methods marked by $^\dagger$, \ie, the drifting model, the KDE plug-in estimator and the NKSME-based model, are those of Tables~\ref{tab:cifar} and~\ref{tab:cifar_cond}, which we trained in the same pipeline with the same generator; for these, we give the best FID for the DINOv3 ViT-B/16 and the MAE-640 encoder, separated by a slash.
The selection rules and the training conditions differ across papers, \eg, in the use of a pre-trained diffusion model or of pre-trained feature networks such as LPIPS, so the table is not a controlled comparison, which is given in Tables~\ref{tab:cifar} and~\ref{tab:cifar_cond}.

\ifdefined\suppbalanceF\suppbalanceF\fi
Our goal is not a state-of-the-art FID.
Because of limited computational resources, we train a generator of moderate size, with about $38$M parameters, for $20{,}000$ steps only and without extensive tuning of the hyperparameters, such as the learning rate, the temperatures, the number of centers, the number $N_g$ of groups, the numbers $N_q$ and $N_p$ of generated and real samples per group, and the training schedule.
Our goal is to show the potential of the NKSME-based model in the controlled comparison with the baselines.

\begin{table}[t]
    \centering
    \footnotesize
    \caption{Typical FID values of generators on CIFAR-10, for reference (see Appendix~\ref{app:comparison} for details).}
    \label{tab:cifar_system}
    \setlength{\tabcolsep}{2.2pt}
    \setlength{\aboverulesep}{0.2ex}
    \setlength{\belowrulesep}{0.3ex}
    \begin{tabular}{@{}lccccc@{}}
        \toprule
        Method & NFE & Features & Params & Unc. & Cond. \\
        \midrule
        \multicolumn{6}{@{}l}{\emph{Multi-step diffusion and flow models}} \\
        DDPM~\cite{ho2020denoising} & 1000 & \ding{55} & 36M & 3.17 & -- \\
        Flow Matching~\cite{lipman2023flow} & 142 & \ding{55} & 171M & 6.35 & -- \\
        EDM~\cite{karras2022elucidating} & 35 & \ding{55} & 56M & 1.97 & 1.79 \\
        \multicolumn{6}{@{}l}{\emph{One-step, distilled from a pre-trained diffusion model}} \\
        CD~\cite{song2023consistency} & 1 & \ding{51} & 56M & 3.55 & -- \\
        DMD~\cite{yin2024one} & 1 & \ding{51} & 56M & 3.77 & 2.66 \\
        \multicolumn{6}{@{}l}{\emph{One-step, trained from scratch}} \\
        StyleGAN2-ADA~\cite{karras2020training} & 1 & \ding{55} & 20M & 2.92 & 2.42 \\
        CT~\cite{song2023consistency} & 1 & \ding{51} & 56M & 8.70 & -- \\
        IMM~\cite{zhou2025inductive} & 1 & \ding{55} & 56M & 3.20 & -- \\
        MeanFlow~\cite{geng2025mean} & 1 & \ding{55} & 55M & 2.92 & -- \\
        Drifting~\cite{deng2026generative}$^\dagger$ & 1 & \ding{51} & 38M & 3.55\,/\,4.83 & 3.27\,/\,2.45 \\
        KDE plug-in$^\dagger$ & 1 & \ding{51} & 38M & 3.75\,/\,4.67 & 3.18\,/\,2.48 \\
        NKSME (ours)$^\dagger$ & 1 & \ding{51} & 38M & 3.55\,/\,3.41 & 2.31\,/\,2.29 \\
        \bottomrule
    \end{tabular}
\end{table}

\subsection{Generated Samples}
\label{app:samples}

\begin{figure*}[p]
    \centering
    \newlength{\condw}\setlength{\condw}{0.42\textwidth}
    \setlength{\tabcolsep}{3pt}
    \renewcommand{\arraystretch}{1.15}
    \begin{tabular}{@{}ccc@{}}
         & Real & NKSME, MAE-640 \\
        airplane & \raisebox{-0.5\height}{\includegraphics[width=\condw]{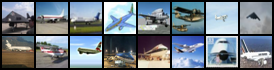}} & \raisebox{-0.5\height}{\includegraphics[width=\condw]{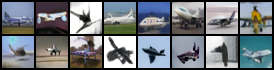}} \\ \addlinespace[4pt]
        automobile & \raisebox{-0.5\height}{\includegraphics[width=\condw]{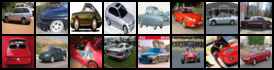}} & \raisebox{-0.5\height}{\includegraphics[width=\condw]{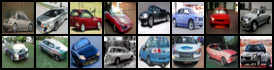}} \\ \addlinespace[4pt]
        bird & \raisebox{-0.5\height}{\includegraphics[width=\condw]{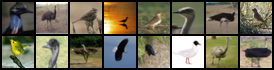}} & \raisebox{-0.5\height}{\includegraphics[width=\condw]{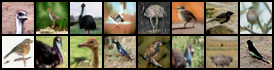}} \\ \addlinespace[4pt]
        cat & \raisebox{-0.5\height}{\includegraphics[width=\condw]{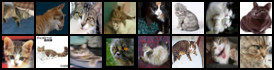}} & \raisebox{-0.5\height}{\includegraphics[width=\condw]{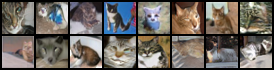}} \\ \addlinespace[4pt]
        deer & \raisebox{-0.5\height}{\includegraphics[width=\condw]{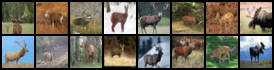}} & \raisebox{-0.5\height}{\includegraphics[width=\condw]{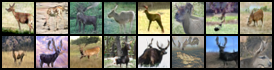}} \\ \addlinespace[4pt]
        dog & \raisebox{-0.5\height}{\includegraphics[width=\condw]{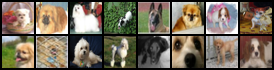}} & \raisebox{-0.5\height}{\includegraphics[width=\condw]{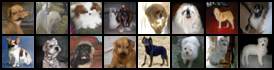}} \\ \addlinespace[4pt]
        frog & \raisebox{-0.5\height}{\includegraphics[width=\condw]{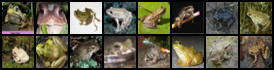}} & \raisebox{-0.5\height}{\includegraphics[width=\condw]{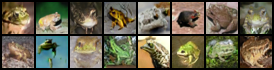}} \\ \addlinespace[4pt]
        horse & \raisebox{-0.5\height}{\includegraphics[width=\condw]{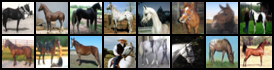}} & \raisebox{-0.5\height}{\includegraphics[width=\condw]{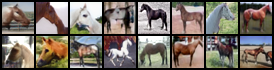}} \\ \addlinespace[4pt]
        ship & \raisebox{-0.5\height}{\includegraphics[width=\condw]{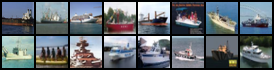}} & \raisebox{-0.5\height}{\includegraphics[width=\condw]{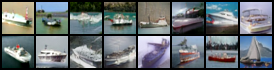}} \\ \addlinespace[4pt]
        truck & \raisebox{-0.5\height}{\includegraphics[width=\condw]{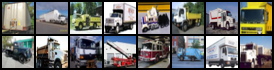}} & \raisebox{-0.5\height}{\includegraphics[width=\condw]{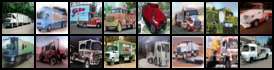}} \\
    \end{tabular}
    \caption{Class-conditional generation on CIFAR-10, one row per class. Left: real images. Right: NKSME, MAE-640.}
    \label{fig:samples_cond}
\end{figure*}

Figure~\ref{fig:samples_uncond} compares randomly drawn real images of CIFAR-10 with uncurated samples of the NKSME-based model trained with the MAE-640 encoder for unconditional generation, which reaches an FID of $3.41$ (Table~\ref{tab:cifar}).
Figure~\ref{fig:samples_cond} does the same for class-conditional generation, with one row per class, and each row places $16$ randomly drawn real images of the class next to $16$ uncurated samples with the same label of the model trained with the MAE-640 encoder, which reaches an FID of $2.29$ (Table~\ref{tab:cifar_cond}).
All samples are generated with a single network evaluation, and none of them is selected.

\end{document}